\documentclass[10pt,twocolumn,letterpaper]{article}

\PassOptionsToPackage{table,dvipsnames}{xcolor}

\usepackage[pagenumbers]{cvpr} % To force page numbers, e.g. for an arXiv version

\usepackage{multirow, multicol}
\usepackage[utf8]{inputenc}
\usepackage{pifont}
\usepackage{booktabs}
\usepackage{colortbl}
\usepackage{array}

\usepackage{array}
\usepackage{tabularx}

\usepackage{colortbl}

\usepackage{cuted}
\usepackage{capt-of}
\usepackage{tikz}
\usepackage{gensymb}
\usepackage{arydshln}

\newcommand{\best}[1]{\cellcolor[HTML]{b8e0bc}\textbf{#1}} % b8e0bc
\newcommand{\second}[1]{\cellcolor[HTML]{fdf6b4}#1} % e0e19d
\newcommand{\third}[1]{\cellcolor[HTML]{ffdcc0}#1} % fdf6b4
\definecolor{cvprblue}{rgb}{0.21,0.49,0.74}
\usepackage[pagebackref,breaklinks,colorlinks,allcolors=cvprblue]{hyperref}

\def\confName{CVPR}
\def\confYear{2027}

\title{Cluster-Robust Information Fusion for RGB-D Gaussian Splatting SLAM in Degenerate Scenes}

\author{Gaia Borghi*, João Carlos Virgolino Soares*, Claudio Semini\\
Dynamic Legged Systems Lab\\
Istituto Italiano di Tecnologia, Genoa, Italy\\
{\tt\small \{gaia.borghi, joao.virgolino, claudio.semini\}@iit.it}\\
\tt\small *Equal contribution
}

\begin{document}
\maketitle

\begin{strip}
    \centering
\includegraphics[
    width=0.9\textwidth,
    keepaspectratio
]{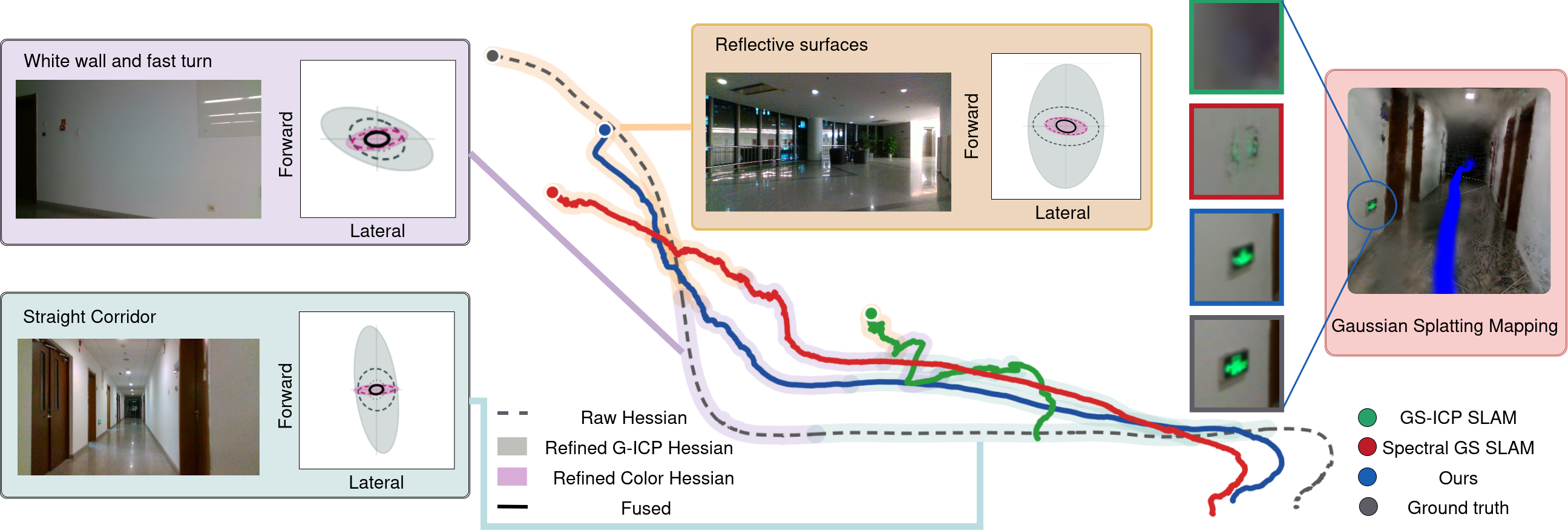}
    \captionsetup{hypcap=false}
    \captionof{figure}{
        \textbf{Overview of CR-GS SLAM.}
        Trajectory comparison on the OpenLORIS Corridor 1-4
        sequence, highlighting reflective surfaces, a
        texture-poor wall, and a geometrically degenerate
        corridor. The information ellipses illustrate the
        effects of directional information correction on
        geometric and photometric constraints.
    }
    \label{fig:teaser}
    \captionsetup{hypcap=true}
\end{strip}
\begin{abstract}
Despite its ability to generate photorealistic scene reconstructions, 3D Gaussian Splatting (3DGS) SLAM still faces challenges in reliable camera tracking in scenes with limited texture or poor geometric structure. Recent approaches address degeneracies through Hessian analysis and additional constraints. However, the Hessian reflects how strongly measurements constrain the solution, not necessarily how reliable those constraints are, and may become overconfident when residuals share common errors. We propose CR-GS SLAM, a joint tracker that estimates the camera pose through a Gauss–Newton optimization over robust G-ICP residuals, a map-to-frame photometric term, and a constant-velocity motion prior. Instead of trusting each term's Hessian, we correct its information using a cluster-robust sandwich estimator over image tiles, reducing confidence along directions affected by correlated residuals. Errors shared by the whole frame, which may escape tile statistics, are addressed through innovation tests between the registration estimates and the motion prior. As a result, each source of information contributes constraints according to its estimated directional reliability. Experiments on TUM RGB-D and OpenLORIS datasets show lower ATE RMSE in structureless and self-similar environments compared with several state-of-the-art methods. On OpenLORIS corridors, our method achieves the lowest error among the evaluated methods, with up to 69\% reduction compared with GS-ICP SLAM, and 21\% compared with Spectral GS-SLAM. The corrected information also reduces the average normalized estimation error squared (ANEES) by approximately a factor of 2.3, while running at 27 FPS on a laptop GPU. The code will be available at \href{https://github.com/iit-DLSLab/CR-GS-SLAM}{https://github.com/iit-DLSLab/CR-GS-SLAM}.

\end{abstract}    
\section{Introduction}

Visual Simultaneous Localization and Mapping (SLAM) enables a camera-equipped system to estimate its motion while simultaneously reconstructing the surrounding environment. Traditional visual SLAM approaches often rely on sparse feature-based representations~\cite{orbslam3, soaresJINT2021}, using detected and matched features for camera tracking and mapping. Alternatively, dense approaches exploit image intensities, depth measurements, or reconstructed surfaces to estimate camera motion while maintaining more detailed scene representations~\cite{kinectfusion2011, dtam2011, Whelan2015ElasticFusionDS}.

More recently, 3D Gaussian Splatting~\cite{kerbl2023GaussianSplatting} has emerged as a promising representation for dense visual SLAM, providing high-fidelity scene reconstruction and efficient rendering. Early 3DGS-SLAM methods~\cite{yan2023gs,keetha2024splatam, yugay2023gaussianslam} used dense photometric optimization for tracking, achieving a high accuracy, but with a high computational cost. To overcome this, recent works adapted more lightweight tracking methods from early SLAM approaches to 3DGS-SLAM, such as Photo-SLAM~\cite{10657868}, that uses feature-based tracking, and GS-ICP SLAM~\cite{10.1007/978-3-031-72764-1_11} that uses Generalized ICP (G-ICP)~\cite{Segal2009GeneralizedICP}, decoupling tracking from rendering.

Despite these advances, reliable tracking remains challenging in environments with limited visual texture, degenerate geometric structure, or misleading observations. Feature-based methods~\cite{10657868} may struggle when distinctive visual features are scarce, while geometric registration becomes poorly constrained in planar or repetitive environments, such as long corridors. Photometric constraints can complement geometry, but are susceptible to illumination changes, reflections, and incorrect correspondences. Recent approaches address aspects of these challenges through observability-aware tracking, as in Spectral GS-SLAM~\cite{tan2026spectral}, or uncertainty-aware measurement weighting, as in VarSplat~\cite{Tran_2026_CVPR} and Dual-Covariance GS-SLAM~\cite{tan2026dualcovariancegaussiansplatting}.

However, the reliability of accumulated registration information is not determined solely by geometric observability or individual measurement uncertainty. Dense registration constructs a pose information matrix by accumulating contributions from numerous geometric or photometric residuals. When these residuals share correlated errors, the conventional Hessian may overestimate the amount of independent information supporting particular motion directions. Consequently, directions that appear strongly constrained according to Hessian eigenvalue analysis may still be unreliable. Conventional degeneracy detection cannot identify this information inflation from the eigenvalues alone.

To address these challenges, we propose \textbf{CR-GS SLAM} (\textit{Correlation Robust Gaussian Splatting SLAM}), a correlation-aware geometric–photometric tracking framework for RGB-D Gaussian Splatting SLAM. Building upon GS-ICP SLAM~\cite{10.1007/978-3-031-72764-1_11}, our approach jointly integrates robust geometric registration, photometric alignment, and a covariance-weighted constant-velocity motion prior in a unified Gauss–Newton formulation. We employ spatially clustered residual statistics to estimate directional information corrections for geometric and photometric constraints, reducing their influence when the nominal Hessians overstate their effective reliability. For geometric registration, we additionally incorporate information-anomaly monitoring and motion-consistency evidence to identify potentially unreliable constraints. This allows the tracker to balance complementary information sources according to their estimated directional reliability. Fig.~\ref{fig:teaser} illustrates the impact of
directional information correction on a challenging
OpenLORIS~\cite{shi2019openlorisscene} corridor sequence, highlighting the effects of geometric degeneracy and reflective surfaces on camera tracking.

Our contributions can be summarized as follows:

\begin{itemize}
    \item We propose a robust joint geometric–photometric registration framework for RGB-D Gaussian Splatting SLAM, integrating G-ICP~\cite{Segal2009GeneralizedICP}, photometric alignment, and motion-prior constraints in a unified pose-estimation formulation.
    \item We introduce a correlation-aware directional information correction that uses spatially clustered residual statistics and geometric motion-consistency mechanisms to adapt the influence of registration constraints, including directions that appear well constrained under conventional Hessian analysis. We show that the proposed reliability correction significantly modifies the tracking Hessian in challenging scenes and that removing these corrections causes substantial degradation in structureless environments.
    \item We demonstrate improved tracking accuracy over existing Gaussian Splatting SLAM methods on challenging RGB-D sequences, achieving the lowest ATE RMSE among the evaluated approaches on all three OpenLORIS~\cite{shi2019openlorisscene} corridors. Our method reduces tracking error by up to 69\% compared with GS-ICP SLAM~\cite{10.1007/978-3-031-72764-1_11} and 21\% compared with Spectral GS-SLAM~\cite{tan2026spectral}, while improving view-synthesis quality. Ablation studies and information-consistency analysis further validate the proposed reliability corrections.
    
\end{itemize}
\section{Related Work}

\noindent \textbf{Geometric and Photometric Tracking.} Classical RGB-D and point cloud registration includes robust direct odometry and joint geometric–photometric alignment~\cite{Kerl2013icra,6696650,
8237287}, as well as covariance-based geometric registration~\cite{Segal2009GeneralizedICP}. Neural dense SLAM methods have explored implicit and point-based scene representations for tracking and mapping,
including ESLAM~\cite{Johari2022ESLAMED}, iMAP~\cite{Sucar2021iMAPIM}, NICE-SLAM~\cite{Zhu2022CVPR}, and Point-SLAM~\cite{Sandström2023ICCV}. Early 3DGS-SLAM approaches~\cite{keetha2024splatam, monogs} optimize camera poses against rendered Gaussian maps. More efficient systems adopt feature-based tracking~\cite{10657868} or geometric Gaussian registration~\cite{10.1007/978-3-031-72764-1_11,pak2025g2sicpslamgeometryawaregaussian, Hu2026sgadslam}. Other methods incorporate complementary constraints, including motion priors~\cite{DENG2026104317} and adaptive photometric trust~\cite{tvg-slam}. While these strategies improve tracking robustness, they do not explicitly characterize the effect of spatially correlated residuals on accumulated pose information.

\noindent \textbf{Registration Degeneracy.} Geometric degeneracy is commonly investigated through Hessian eigenstructure analysis, correspondence-level localizability, and probabilistic modeling of Hessian uncertainty~\cite{zhang2016icra,tuna2024xicp,
10723766}. Complementary photometric constraints can improve
localizability in geometrically degenerate environments~\cite{coinlio}.
In RGB-D Gaussian Splatting SLAM, Spectral GS-SLAM~\cite{tan2026spectral} identifies poorly constrained directions through Hessian eigenvalue analysis and Gaussian-normal planarity statistics, adaptively introducing feature-based constraints in degenerate subspaces. However, this approach primarily addresses directions with insufficient nominal information. Directions that appear strongly constrained may still be unreliable when many observations share correlated errors, a limitation not directly characterized by Hessian eigenvalue analysis. 

\noindent \textbf{Registration Covariance and Reliability.} ICP covariance estimation has been studied under dependent correspondences, rematching effects, initialization uncertainty, and sensor biases~\cite{censi2007accurate, bonnabel2016covariance,brossard2020icpcov}, relying on explicit assumptions about measurement or initialization uncertainty. In Gaussian SLAM, uncertainty-aware methods model sensor, depth, appearance, or scene uncertainty~\cite{hu2024cgslam,zhu2026vbgsslam}. Dual-Covariance GS-SLAM~\cite{tan2026dualcovariancegaussiansplatting} separates rendering and tracking covariances using a sensor noise model, whereas VarSplat~\cite{Tran_2026_CVPR} learns appearance variance to weight unreliable observations. Our approach instead uses spatially aggregated residual gradients to estimate potentially inflated directional pose information and conservatively attenuate unreliable constraints.

Cluster-robust covariance estimation~\cite{liang1986longitudinal} provides a complementary approach by accounting for dependence within groups of observations. Building on this principle, our method corrects geometric and photometric information directionally using spatially clustered residual statistics, complemented by motion-consistency checks for potentially unreliable geometric constraints.

\section{Methodology}

\begin{figure*}[t]
    \centering
    \includegraphics[width=0.75\textwidth, keepaspectratio]{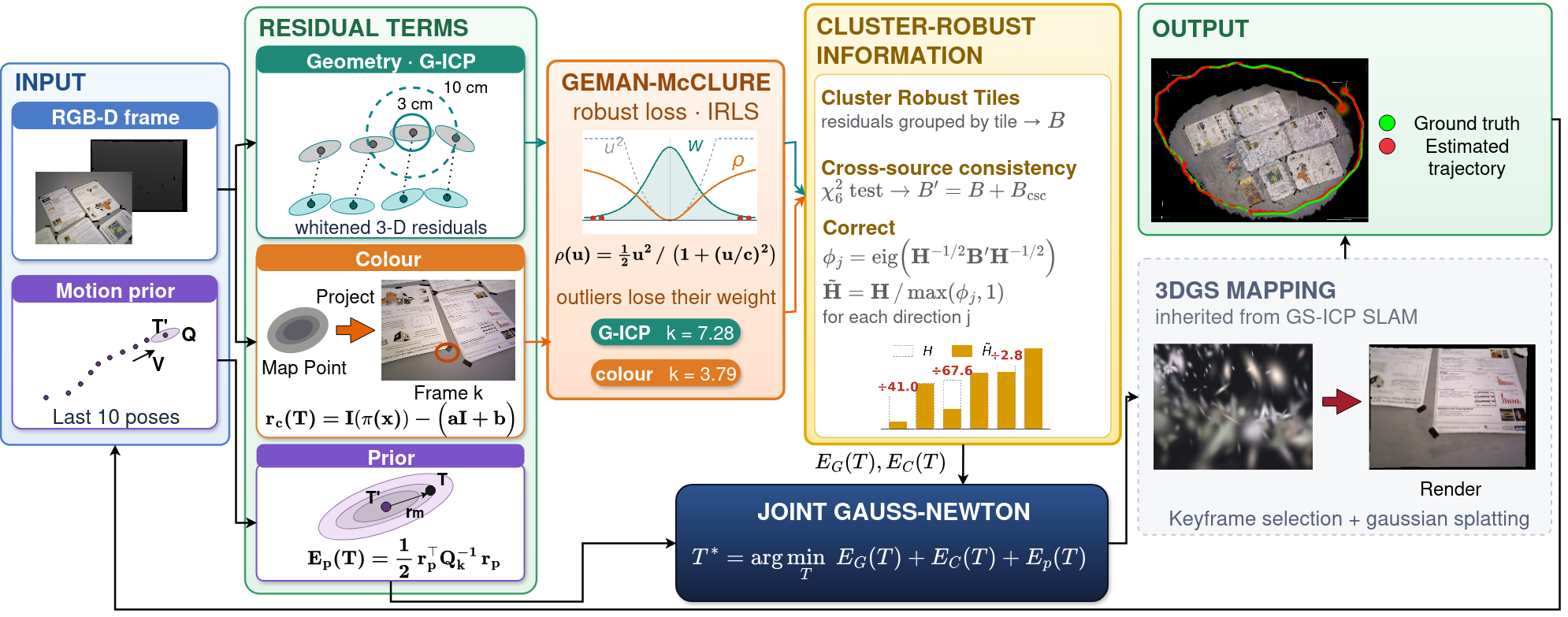}
    \caption{\textbf{System overview:} Geometric (G-ICP), color and motion prior residuals are fused in a single Gauss-Newton optimization problem. Color and geometric residuals are robustified with a Geman McClure loss through IRLS weights. Each term's information is further corrected for spatially correlated residuals: residuals are clustered by image tile and a cluster-robust score covariance $B$ is estimated. The information is reduced along the directions where $\mathbf B$ exceeds it. A cross-source check further down-weights a term along directions where it disagrees with the other sources. The 3DGS mapping is inherited from GS-ICP-SLAM \cite{10.1007/978-3-031-72764-1_11}.}
    \label{fig:system_overview}
\end{figure*}

The proposed system, CR-GS SLAM, illustrated in Fig.~\ref{fig:system_overview}, consists of parallel tracking and 3D Gaussian Splatting mapping processes. We retained the mapper of GS-ICP SLAM~\cite{10.1007/978-3-031-72764-1_11}, while the tracker has been replaced by a joint pose estimation framework combining robust geometric registration, Colored-ICP-style~\cite{8237287} photometric alignment and a constant-velocity motion prior. The contribution of each term is adjusted according to its estimated directional reliability, reducing the influence of constraints affected by degeneracy, correlated residual errors, or disagreement between information sources.

For each RGB-D frame $k$, the tracker predicts the pose $T_{prior}$ from the motion model, it then runs robust G-ICP and the photometric term. It solves the joint pose-estimation problem and outputs the final camera pose $T_k$, which drives the velocity update, keyframe selection and map update. 

\subsection{Motion prior}
The camera constant velocity is estimated by a least squares line fit on the last $N_v$ poses, expressed relative to the last one:
\begin{equation}
    \mathbf z_i=\operatorname{Log}(\mathbf T_\text{k-1}^{-1}\mathbf T_i)\approx\mathbf z_0+(t_i-t_\text{k-1})\,\boldsymbol\nu
\end{equation}
where $t_i$ denotes the timestamp at frame $i$ and $\boldsymbol\nu$ is the estimated constant twist. 

The prediction and its covariance can be computed as:
\begin{equation}
\begin{gathered}
  \mathbf T_\text{prior}=\mathbf T_{k-1}\operatorname{Exp}(\Delta t\,\boldsymbol\nu),\\
  \mathbf Q=\sum_{i=k-N_v}^{k-1}\varpi_i^2\,\boldsymbol\Sigma_i + \mathbf N,\qquad
  \varpi_i=\Delta t\,h_i+\delta_{i,k-1},
\end{gathered}
\end{equation}
\noindent where $\Sigma_i$ is the posterior covariance, $\delta_{i,k-1}$ is the Kronecker delta, $h_i$ is the least-squares weight of pose $i$ and $N$ is the process noise estimated from the scatter of the line-fit residuals.

When no velocity is available $T_{prior}=T_{k-1}$.

\subsection{Geometric-Photometric Registration}

The camera-to-world transformation $\mathbf T_k=[\mathbf R_k,\mathbf t_k]\in SE(3)$ is estimated by a right-multiplicative perturbation:
\begin{equation}
    \mathbf T \leftarrow \mathbf T\operatorname{Exp}(\delta\boldsymbol\xi^\wedge),
    \qquad
    \delta\boldsymbol\xi =
    \begin{bmatrix}
        \delta\boldsymbol\omega^\top & \delta\mathbf v^\top
    \end{bmatrix}^{\!\top}\in\mathbb R^6.
\end{equation}
As in GS-ICP SLAM \cite{10.1007/978-3-031-72764-1_11}, each frame is sampled on a regular pixel grid, and every pixel with a valid depth is back-projected to a 3D point $D(u,v)\,\mathbf K^{-1}[u\ v\ 1]^\top$, with $D$ being the depth map and $\mathbf K$ the intrinsic matrix. Points closer than $d_{trunc}$ are trackable: they are the source points that G-ICP aligns with the map and will become trackable Gaussians. Farther points are added to the map for rendering only. The photometric term uses the gray image $I_k$ and the depth sampled on the same pixel grid.

\noindent \textbf{Geometric term.} For each geometric correspondence between a trackable source point $\mathbf p_i$ in camera frame and its nearest map point $\mathbf q_i$ in world frame, the G-ICP residual is
\begin{equation}
    \mathbf e_i^g(\mathbf T)
    =\mathbf q_i-(\mathbf R\mathbf p_i+\mathbf t).
\end{equation}
Its combined covariance, held fixed during the joint refinement, is
\begin{equation}
    \mathbf C_i^g
    =\mathbf C_i^{\mathrm{map}}
     +\mathbf R_g\mathbf C_i^{\mathrm{src}}\mathbf R_g^\top,
\end{equation}
\noindent where $\mathbf R_g$ is the rotation estimated by the G-ICP alignment and $\mathbf C_i^{\mathrm{map}}$, $\mathbf C_i^{\mathrm{src}}$ are local surface covariances, normalized to encode the shape of the surface. 

Each residual is then measured by its Mahalanobis distance and normalized:
\begin{equation}
    u_i^g
    =\frac{\sqrt{(\mathbf e_i^g)^\top
         (\mathbf C_i^g)^{-1}\mathbf e_i^g}}{s_g},
\end{equation}
\noindent with $s_g$ denoting the geometric residual scale estimated as $s_g^2=\mathrm{med}_i\big((\mathbf e_i^g)^\top(\mathbf C_i^g)^{-1}\mathbf e_i^g\big)/\chi^2_{3,0.5}$.
To compute the geometric estimated pose $T_g$, the G-ICP term runs twice with a coarse and then a fine correspondence threshold, to account for large movements; its result is the geometric pose $\mathbf T_g=[\mathbf R_g,\mathbf t_g]$.

\paragraph{Photometric term}
Each map Gaussian $\mathbf X_j$ is expressed in the camera frame, $\mathbf x_j=\mathbf T^{-1}\mathbf X_j$, and projected into the image, where the measured point depth gives the observed surface point $\mathbf p_j$ with normal $\mathbf n_j$. Following \cite{8237287}, the target plane projection is constructed:
\begin{equation}
    \mathbf x_j^{\pi}
    =\mathbf x_j
    -\bigl[\mathbf n_j^\top(\mathbf x_j-\mathbf p_j)\bigr]\mathbf n_j.
\end{equation}
The photometric residual is then
\begin{equation}
    r_j^c(\mathbf T)
    =I_k\!\left(\pi(\mathbf x_j^{\pi})\right)
      -\bigl(aI_j^{\mathrm{map}}+b\bigr),
\end{equation}
\noindent where $\pi(\cdot)$ is the pinhole projection, $a$ and $b$ are affine brightness-compensation parameters and $I_j^{\mathrm{map}}$ is the observed map color/intensity. 

The photometric term is evaluated coarse-to-fine on an image pyramid. 
Unlike~\cite{8237287}, where the color gradient is estimated from neighboring map points on each tangent plane, we take the gradient of the current image at the projection, as in direct photometric alignment. The image gradient is lifted to 3D and restricted to the target plane giving the Jacobian:
\begin{equation}
    \mathbf d_j=(\mathbf I_3-\mathbf n_j\mathbf n_j^\top)
      \Big(\frac{\partial\pi}{\partial\mathbf x}\Big)^{\!\top}\!\nabla I_k,
    \qquad
    \mathbf J_j^c=\big[\,(\mathbf d_j\times\mathbf x_j)^\top\ \ -\mathbf d_j^\top\,\big],
\end{equation}
The residuals with low gradient are discarded. Among the map points visible from $T_{prior}$, the system selects points with the largest image gradient plus points evenly spread over the remainder. This strategy is introduced so that the term is not concentrated only on few edges.

Each photometric residual is normalized by its noise level: $u_j^c=r_j^c/s_c$, where $s_c$ is a robust estimate of its standard deviation, computed at the first iteration of each pyramid level and held fixed.

\subsection{Geman-McClure: Robust Registration Terms}

We employ the Geman--McClure~\cite{geman1987statistical,sandro2025} robust penalty and its IRLS weight,
\begin{align}
    \rho_{\mathrm{GM}}(u)
       &=\frac{1}{2}\frac{u^2}{1+u^2/k_m^2},
    \\
    w_{\mathrm{GM}}(u)
       &=\frac{1}{(1+u^2/k_m^2)^2}.
\end{align}
where $k_m$ is the Geman McClure scale parameter.

The robust geometric weights $w_i^g=w_\mathrm{GM}(u_i^g, k_g)$ are obtained in the G-ICP front-end and retained in the joint refinement; while the photometric weights
$w_j^c=w_\mathrm{GM}(u_j^c, k_c)$ are updated at every iteration. Let $\bar{\mathbf r}_m$ and $\bar{\mathbf J}_m$ be the stacked robustly weighted and normalized residuals and Jacobians for modality $m\in\{g,c\}$, each residual is normalized by its noise model ($\mathbf C_i^g$ or $s_c$) and scaled by the square root of its robust weight. Their local Gauss--Newton quantities are
\begin{equation}
    \mathbf H_m
      =\bar{\mathbf J}_m^\top\bar{\mathbf J}_m,
    \qquad
    \mathbf g_m
      =\bar{\mathbf J}_m^\top\bar{\mathbf r}_m.
\end{equation}
Only for the geometric term, the Hessian $\mathbf H_g$ is computed once at the reference pose $\mathbf T_g$ and kept fixed, as it captures the constraint structure of the map geometry. While $\mathbf g_g$ is recomputed at each iteration to account for residual changes as the pose is updated. Since covariance normalization preserves the relative geometric constraints but removes their absolute scale, the geometric rows are multiplied by $\sqrt\gamma$, with
$\gamma=(\det\mathbf H_\text{iso}/\det\mathbf H_g)^{1/6}$, where $\mathbf H_\text{iso}$ is the information of the same correspondences under isotropic noise $\sigma_\text{iso}^2\mathbf I_3$. $\mathbf H_m$ assumes independent residuals, which is corrected by cluster-robust step (see Section \ref{sec:cluster_robust}).

\subsection{Cluster-Robust Information}
\label{sec:cluster_robust}
Gauss-Newton uses $\mathbf H_m$ as the information of the term. In degenerate scenes $\mathbf H_m$ might be overconfident, since neighboring residuals might share correlated errors, due to incorrect map patches, depth bias, specular or reflective areas. CR-GS SLAM therefore estimates corrections to the effective directional information of each term.

\noindent \textbf{Cluster Robust Tiles.} The case of neighboring residuals sharing errors is addressed by a tile based analysis. Under independent, correctly modeled residuals, \(B_m\approx H_m\); correlations can inflate \(B_m\) along certain directions. 
Following cluster-robust (sandwich)
inference~\cite{liang1986longitudinal}, the system estimates $\mathbf B_m$ by partitioning the residuals into square image tiles $\ell$, assumed independent across tiles, but arbitrarily correlated within a tile and estimate $
  \mathbf B_m=\sum_\ell \bar{\mathbf J}_\ell^\top\bar{\mathbf r}_\ell\bar{\mathbf r}_\ell^\top\bar{\mathbf J}_\ell$,
where $\bar{\mathbf J}_\ell$ and $\bar{\mathbf r}_\ell$ are the rows of $\bar{\mathbf J}_m$ and $\bar{\mathbf r}_m$ in tile $\ell$, evaluated at the term's own optimum and with the CR2 small-sample correction \cite{bell2002bias}.

Comparing
$\mathbf B_m$ with $\mathbf H_m$,
\begin{equation}
  \mathbf H_m^{-1/2}\mathbf B_m\mathbf H_m^{-1/2}=\mathbf Z\,\mathrm{diag}(\phi_1,\dots,\phi_6)\,\mathbf Z^\top,
\end{equation}
gives the design effect $\phi_j$: how much more the data actually scatter along direction $j$ than $\mathbf H_m$ assumes. The corrected information is  then computed as:
\begin{equation}
  \tilde{\mathbf H}_m=\mathbf H_m^{1/2}\mathbf Z\,
  \mathrm{diag}\big(1/\max(\phi_j,1)\big)\,\mathbf Z^\top\mathbf H_m^{1/2}.
\end{equation}
The corrected information is divided by $\phi_j$ along directions where the data scatter more than modeled, and never increased. 
Furthermore, to ensure that the correction changes how much a term counts in each direction but not where it pulls, the gradient $\tilde{\mathbf g}_m$ is rescaled accordingly, so that $\tilde{\mathbf H}_m^{-1}\tilde{\mathbf g}_m=\mathbf H_m^{-1}\mathbf g_m$.

In G-ICP, the normalized covariances over-estimate the residual scatter, so the geometric design effects are $\ll1$ and the correction would never act. Therefore, the proposed implementation measures tile correlation starting from the sequence history. $\mathbf B_g$ is replaced by $\mathbf B_g/\theta_k$, where $\theta_k$ is a robust upper bound, over the previous frames, of the largest geometric design effect, $\psi=\lambda_\text{max}(\mathbf H_g^{-1/2}\mathbf B_g\mathbf H_g^{-1/2})$, with $\lambda(\cdot)$ the largest eigenvalue. This method ensures that geometry is cut when tile correlation is abnormally high.
\noindent \textbf{Cross-source consistency.} Errors shared by many residuals, such as geometric registration sliding along a corridor, may not be adequately characterized by local tile analysis. This motivates additional cross-source consistency checks. Therefore, the system checks each source term against a reference. If they disagree significantly, $\boldsymbol\Delta^\top\mathbf S^{-1}\boldsymbol\Delta\ge\chi^2_6$, with $\boldsymbol\Delta$ their difference and $\mathbf S$ the sum of their covariances, the disagreement is attributed to each source according to its uncertainty. For each term $m$ the attributed share is $\boldsymbol\eta=\mathbf H_m^{-1}\mathbf S^{-1}\boldsymbol\Delta$ large where the term is poorly constrained and small where it is reliable. This share is added to $\mathbf B_m$ as $\mathbf B_\text{csc}=\sum_{s=1}^{6}\big(\lambda_s\,\mathbf v_s^\top\boldsymbol\eta\big)^2\,\mathbf v_s\mathbf v_s^\top$, with ($\lambda_s,\mathbf v_s$) the eigenpairs of $\mathbf H_m$. This cuts the term weight only along the directions where its share exceeds one standard deviation.

G-ICP is compared with the motion prior, since its drift along a poorly constrained direction contradicts the expected motion. The photometric term is compared with the motion prior combined with the corrected geometry, the best reference once G-ICP has been checked. This targets over-confidence on poorly textured surfaces, including the prior in the check keeps the reference defined in every direction, even when geometry alone would degenerate.

\subsection{Joint Estimation}
The pose of frame $k$ is computed as:
\begin{equation}
  \mathbf T_k=\arg\min_{\mathbf T}\ \tfrac12\,\mathbf r_p^\top\mathbf Q^{-1}\mathbf r_p
  +\tfrac12\sum_i\big\|\bar{\mathbf r}_i^g(\mathbf T)\big\|^2
  +\sum_j\rho_\mathrm{GM}(u_j^c, k_c),
  \label{eq:cost_f}
\end{equation}
 where $\mathbf r_p=\operatorname{Log}(\mathbf T_\text{prior}^{-1}\mathbf T)$ is the prior residual. 
 
 The geometric term uses the G-ICP's own Geman-McClure weights, while the photometric term keeps its robust loss. Gauss-Newton, starting from $T_{prior}$ is used to minimize (\ref{eq:cost_f}). Each source term enters with its corrected information and gradient $(\tilde{\mathbf H}_m,\tilde{\mathbf g}_m)$ (Sec. \ref{sec:cluster_robust}):
 \begin{equation}
\begin{gathered}
  \mathbf A=\mathbf Q^{-1}+\tilde{\mathbf H}_g+\tilde{\mathbf H}_c,\qquad
  \mathbf b=\mathbf Q^{-1}\mathbf r_p+\tilde{\mathbf g}_g+\tilde{\mathbf g}_c,\\
  \mathbf T\leftarrow\mathbf T\operatorname{Exp}(-\mathbf A^{-1}\mathbf b).
\end{gathered}
\end{equation}
The output is $\mathbf T_k$ with covariance $\boldsymbol\Sigma_k\approx\mathbf A^{-1}$. A data term without support at an iterate is omitted, and only if both are absent does the pose fall back to $\mathbf T_\text{prior}$.

\subsection{Keyframes and Mapping}
A frame is selected as a keyframe when its overlap ratio, defined as the fraction of G-ICP source points within $\sqrt{\tau_o}$ of the map, falls below $\rho_{kf}$, as in \cite{10.1007/978-3-031-72764-1_11}. New keyframe points are transformed using $\mathbf T_k$, and those far from the existing map are initialized as trackable Gaussians. These are later integrated into the G-ICP target and photometric map.

Mapping follows GS-ICP SLAM~\cite{10.1007/978-3-031-72764-1_11}. Gaussians are initialized using the G-ICP covariances to determine their rotations and scales. The map is optimized using a combination of photometric and depth losses.
\section{Results}

\subsection{Experimental Setup}
 The proposed implementation was evaluated on two public RGB-D datasets, and compared to state-of-the-art methods. All experiments were conducted on a laptop with a NVIDIA RTX 5060 and a AMD Ryzen™ AI 7 350 CPU.

\noindent \textbf{Datasets.}
CR-GS SLAM was tested on sequences from two complementary datasets, to evaluate its robustness under different types of degeneracies:
\begin{itemize}
    \item TUM RGB-D Dataset~\cite{sturm12iros}: we used the structureless (nostructure\_texture near, far and validation) and textureless sequences (structure\_notexture near, far and validation), which isolate the two failure cases of our sources. In structureless scenes the camera moves over a flat surface, while in textureless scenes the surface has no visual texture. As baseline, we added three non-degenerate sequences (FR1 Desk, FR2 xyz and FR3 Long office).
    \item OpenLORIS Dataset \cite{shi2019openlorisscene}: we used three corridor sequences (corridor1-2, corridor1-3 and corridor1-4). The selected sequences present long indoor trajectories through a building containing several degenerate regions: narrow corridors, white walls and reflective areas.
\end{itemize}

Further experiments were conducted on the Replica dataset~\cite{replica19arxiv}, shown in the supplementary materials.

\noindent \textbf{Baselines.}
We compare against the GS-ICP SLAM~\cite{10.1007/978-3-031-72764-1_11} baseline, and three groups of methods: non real-time GS SLAM systems SplaTAM~\cite{keetha2024splatam}, MonoGS~\cite{monogs} and  VarSplat~\cite{Tran_2026_CVPR}, feature-based ORB-SLAM3~\cite{orbslam3} and Photo-SLAM~\cite{10657868} and the covariance-based registration methods Spectral GS-SLAM~\cite{tan2026spectral} and Dual Covariance GS SLAM~\cite{tan2026dualcovariancegaussiansplatting}. VarSplat, GS-ICP SLAM, Photo-SLAM and Spectral GS-SLAM are tested on the same laptop as our method. Each method evaluated locally was run five times, and the median result is reported. For the remaining methods we report the published results: Dual Covariance GS-SLAM and ORB-SLAM3 from~\cite{tan2026dualcovariancegaussiansplatting}, and SplaTAM and MonoGS from~\cite{tan2026spectral}.

\noindent \textbf{Metrics.}
Tracking accuracy is measured by the Root Mean Squared Error (RMSE) of the Absolute Pose Error (APE). Rendering quality is measured by PSNR, SSIM, and LPIPS. The reliability correction performed on the Hessian was evaluated using the average normalized estimation error squared
(ANEES). Lastly, computational efficiency is measured by the frame rate (FPS).

\subsection{Tracking and Rendering Performance}

\begin{table*}[t]
\centering
\caption{RMSE (m) comparison on RGB-D TUM and OpenLORIS datasets. The results are highlighted as \colorbox[HTML]{b8e0bc}{\textbf{best}}, \colorbox[HTML]{fdf6b4}{second} and \colorbox[HTML]{ffdcc0}{third}.}
\label{tab:rmse_comparison}
\scriptsize
\setlength{\tabcolsep}{3pt}
\resizebox{\textwidth}{!}{%
\begin{tabular}{lcccccccccccccc}
\toprule
\textbf{Method} (Trajectory length)
& \shortstack{\textbf{FR1 Desk}\\\scriptsize (10.6 m)}
& \shortstack{\textbf{FR2 XYZ}\\\scriptsize (9.7 m)}
& \shortstack{\textbf{FR3 Long Office}\\\scriptsize (22.2 m)}
& \shortstack{\textbf{NS-T Near}\\\scriptsize (13.8 m)}

& \shortstack{\textbf{NS-T Far}\\\scriptsize (4.5 m)}
& \shortstack{\textbf{NS-T Near Val.}\\\scriptsize (15.0 m)}

& \shortstack{\textbf{NS-T Far Val.}\\\scriptsize (5.5 m)}
& \shortstack{\textbf{S-NT Near}\\\scriptsize (4.4 m)}
& \shortstack{\textbf{S-NT Far}\\\scriptsize (4.6 m)}
& \shortstack{\textbf{S-NT Near Val.}\\\scriptsize (4.7 m)}
& \shortstack{\textbf{S-NT Far Val.}\\\scriptsize (5.5 m)} 
& \shortstack{\textbf{Corridor 1-2}\\\scriptsize (143 m)}
& \shortstack{\textbf{Corridor 1-3}\\\scriptsize (74.8 m)}
& \shortstack{\textbf{Corridor 1-4}\\\scriptsize (69.9 m)}\\
\midrule

\multicolumn{12}{c}{\textit{Photometric Error — Non-Real-Time Methods}} \\
\hline
SplaTAM~\cite{keetha2024splatam} 
& 0.0335 & \third{0.0124}& 0.0516 & 0.0449 & 0.0949 & \third{0.0365}& \third{0.0532}& \third{0.0227}& 0.0454 & \third{0.0281}& \third{0.0414}&-&-&- \\

MonoGS~\cite{monogs} 
& \best{0.0148} & 0.0145& \best{0.0150} & 0.1186 & \best{0.0410} & 0.0537& \best{0.0368}& 0.2691& 0.1039 & 0.2874& 0.1863&-&-&- \\

VarSplat~\cite{Tran_2026_CVPR}
& OOM & OOM & 0.0360& 0.0536& \third{0.0699}& 0.0657& 1.9636& 5.7823 & \best{0.0204}& 0.1600& \best{0.0214}& OOM & OOM & FAIL\\

\hline
\multicolumn{12}{c}{\textit{Feature Based Methods}} \\
\hline
ORB-SLAM3~\cite{orbslam3}
&\third{0.0170}& \second{0.0040}& \second{0.0170}& \second{0.0227} & 0.1007& - & - & FAIL & FAIL & - & - &-&-&-\\

Photo-SLAM~\cite{10657868}
& \second{0.0163}& \best{0.0035}& \third{0.0205}& \third{0.0263}& 0.0737& \best{0.0134}& \second{0.0371}& FAIL & FAIL & FAIL & FAIL &OOM&OOM&OOM\\

\hline
\multicolumn{12}{c}{\textit{ICP Based Methods}} \\
\hline

GS-ICP SLAM~\cite{10.1007/978-3-031-72764-1_11}
& 0.0504& 0.0236& 0.0719& 1.9428 & 1.1568 & 1.9193 & 1.4304& 0.04926& 0.0502 & \best{0.0126}& 0.0664& \second{15.0119}& \third{12.5738}& \third{11.8090}\\

Spectral GS-SLAM~\cite{tan2026spectral}
& 0.0289& 0.0225& 0.1055& 0.0576& 0.2595& 0.1431& 0.2118& \best{0.0177}& \second{0.0259}& \second{0.0131}& 0.0793& OOM& \second{5.6456}& \second{4.5646}\\

Dual Covariance~\cite{tan2026dualcovariancegaussiansplatting}
& 0.0194& 0.0155 & 0.0223& \best{0.0203}& 0.0900 & - & - & \second{0.0186}& 0.0493 & - & - &-&-&-\\

CR-GS SLAM (Ours)
& 0.0562& 0.0201& 0.0515& 0.0480& \second{0.0698}& \second{0.0351}& 0.0870& 0.0616& \third{0.0414}& 0.0883& \second{0.0398}&\best{9.5315}& \best{4.9919}& \best{3.6262}\\
\bottomrule
\end{tabular}%
}
\vspace{1mm}
\begin{minipage}{\textwidth}
\scriptsize
NS: No Structure; S: Structure; T: Texture; NT: No Texture;
Val.: Validation; OOM: Out of memory; FAIL: Failed.
\end{minipage}
\end{table*}

\begin{table*}[!t]
  \centering
  \caption{View synthesis evaluation on TUM RGB-D and OpenLORIS. The results are highlighted as \colorbox[HTML]{b8e0bc}{\textbf{best}}, \colorbox[HTML]{fdf6b4}{second} and \colorbox[HTML]{ffdcc0}{third}.}
  \label{tab:rendering}
  \footnotesize
  \setlength{\tabcolsep}{2pt}
  \resizebox{0.95\linewidth}{!}{
    \begin{tabular}{llcccccccccccccc}
      \toprule
      \textbf{Method}&
      & \textbf{FR1 Desk}
      & \textbf{FR2 XYZ}
      & \textbf{FR3 Long Office}
      & \textbf{NS-T Near}
      & \textbf{NS-T Far}
      & \textbf{NS-T Near Val.}
      & \textbf{NS-T Far Val.}
      & \textbf{S-NT Near}
      & \textbf{S-NT Far}
      & \textbf{S-NT Near Val.}
      & \textbf{S-NT Far Val.}
      & \textbf{Corridor 1-2}
      & \textbf{Corridor 1-3}
      & \textbf{Corridor 1-4} \\
      \midrule

      \multirow{3}{*}{VarSplat~\cite{Tran_2026_CVPR}} &
      PSNR $\uparrow$
      & OOM & OOM & \best{23.31} & \best{27.07} & \best{31.19} & \best{26.30} & \best{30.87} & \best{33.04} & \best{35.35} & \best{32.49} & \best{34.90} & OOM & OOM & FAIL \\
      & SSIM $\uparrow$
      & OOM & OOM & \best{0.876} & \best{0.902} & \best{0.965} & \best{0.893} & \best{0.948} & \best{0.948} & \best{0.967} & \third{0.939} & \best{0.967} & OOM & OOM & FAIL \\
      & LPIPS $\downarrow$
      & OOM & OOM & \third{0.256} & 0.275 & \second{0.132} & 0.286 & \second{0.164} & 0.262 & 0.197 & 0.283 & 0.188 & OOM & OOM & FAIL \\

      \midrule

      \multirow{3}{*}{Photo-SLAM~\cite{10657868}} &
      PSNR $\uparrow$
      & \best{21.05} & \second{22.67} & \second{22.60} & \second{26.94} & \second{27.53} & \second{24.93} & \second{25.00} & FAIL & FAIL & FAIL & FAIL & OOM & OOM & OOM \\
      & SSIM $\uparrow$
      & \best{0.746} & 0.770 & 0.721 & \second{0.868} & \second{0.894} & \second{0.811} & \second{0.884} & FAIL & FAIL & FAIL & FAIL & OOM & OOM & OOM \\
      & LPIPS $\downarrow$
      & \best{0.235} & \third{0.167} & \best{0.217} & \best{0.140} & \best{0.125} & \best{0.164} & \best{0.135} & FAIL & FAIL & FAIL & FAIL & OOM & OOM & OOM \\

      \midrule

      \multirow{3}{*}{GS-ICP SLAM~\cite{10.1007/978-3-031-72764-1_11}} &
      PSNR $\uparrow$
      & 17.26 & \third{21.16} & 18.89 & 17.43 & 19.25 & 17.81 & 18.28 & \third{27.59} & \second{31.74} & \third{28.96} & \third{30.72} & \second{18.13} & \third{23.00} & \third{17.15} \\
      & SSIM $\uparrow$
      & 0.699 & \second{0.797} & \third{0.724} & 0.743 & 0.780 & 0.719 & 0.763 & \second{0.945} & \third{0.946} & \best{0.943} & \second{0.945} & \second{0.639} & \third{0.695} & \third{0.682} \\
      & LPIPS $\downarrow$
      & 0.319 & \second{0.161} & 0.296 & 0.519 & 0.420 & 0.522 & 0.436 & \second{0.149} & \second{0.143} & \second{0.159} & \best{0.159} & \second{0.683} & \third{0.634} & \third{0.625} \\

      \midrule

      \multirow{3}{*}{Spectral GS-SLAM~\cite{tan2026spectral}} &
      PSNR $\uparrow$
      & \third{17.39} & 20.94 & 17.63 & 22.99 & 22.79 & 21.82 & 21.54 & 27.53 & 27.81 & 24.69 & 27.52 & OOM & \second{25.13} & \second{18.38} \\
      & SSIM $\uparrow$
      & \third{0.702} & \third{0.796} & 0.701 & 0.823 & 0.822 & 0.777 & 0.805 & \second{0.945} & 0.931 & 0.924 & 0.930 & OOM & \second{0.733} & \second{0.698} \\
      & LPIPS $\downarrow$
      & \third{0.315} & 0.171 & 0.316 & \third{0.209} & 0.218 & \third{0.272} & 0.245 & \best{0.143} & \best{0.139} & \best{0.156} & \third{0.167} & OOM & \best{0.470} & \second{0.461} \\

      \midrule

      \multirow{3}{*}{CR-GS SLAM (Ours)} &
      PSNR $\uparrow$
      & \second{18.74} & \best{22.85} & \third{20.94}
      & \third{24.95} & \third{27.02}
      & \third{24.41} & \third{24.06}
      & \second{29.31} & \third{31.35}
      & \second{29.33} & \second{31.59}
      & \best{23.84} & \best{27.83} & \best{22.51} \\
      & SSIM $\uparrow$
      & \second{0.731} & \best{0.824} & \second{0.765}
      & \third{0.825} & \third{0.872}
      & \third{0.804} & \third{0.848}
      & 0.943 & \second{0.947}
      & \second{0.942} & \second{0.945}
      & \best{0.748} & \best{0.770} & \best{0.773} \\
      & LPIPS $\downarrow$
      & \second{0.293} & \best{0.145} & \second{0.228}
      & \second{0.196} & \third{0.170}
      & \second{0.206} & \third{0.190}
      & \third{0.192} & \third{0.158}
      & \third{0.189} & \second{0.166}
      & \best{0.540} & \second{0.505} & \best{0.392} \\

      \bottomrule
    \end{tabular}}%
\end{table*}

\begin{figure}[t]
    \centering

    \begin{subfigure}{0.5\columnwidth}
        \centering
        \includegraphics[width=\linewidth, height=2.0cm]{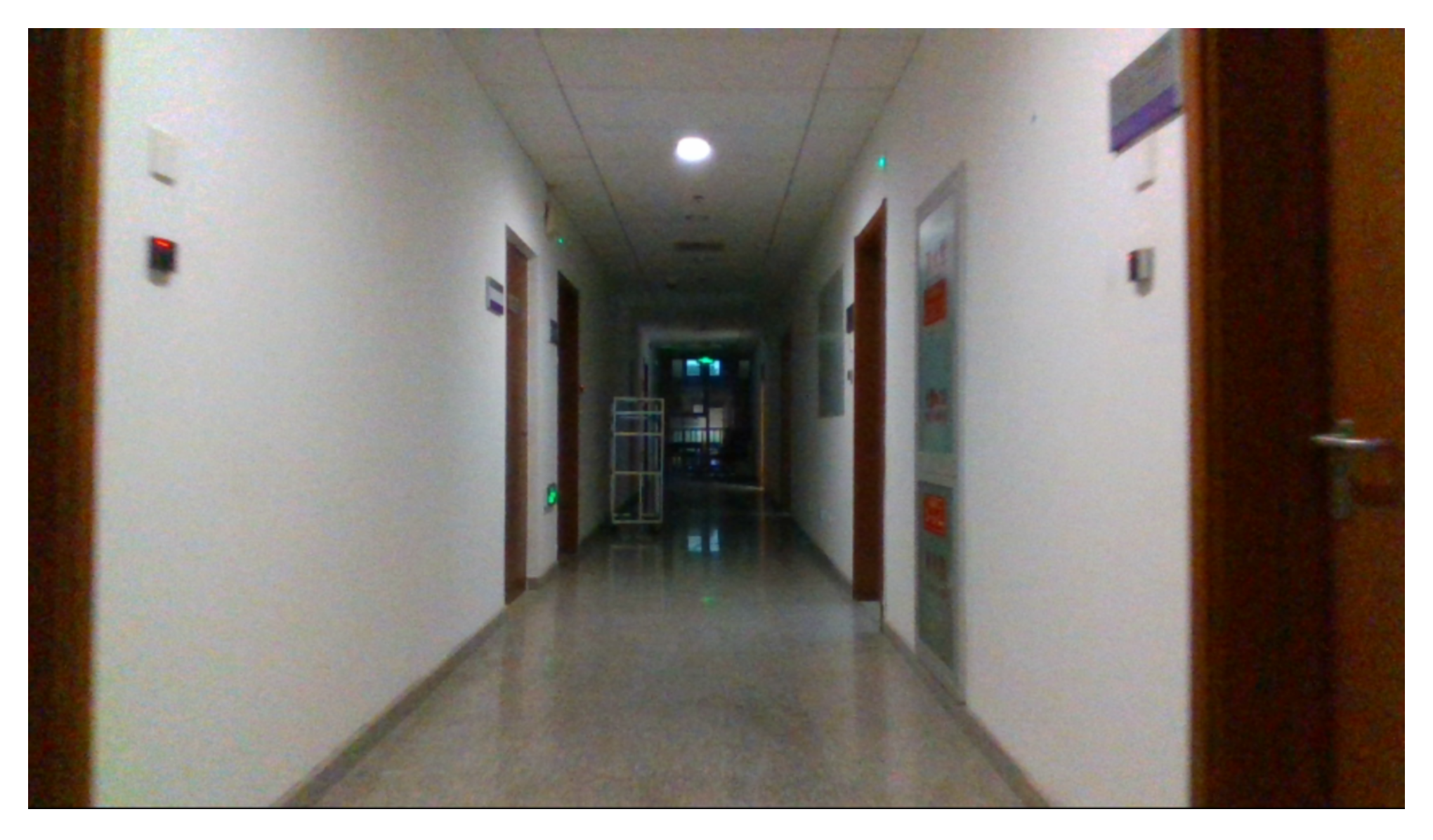}
        \caption{Ground Truth}
    \end{subfigure}
    \hfill
    \begin{subfigure}{0.48\columnwidth}
        \centering
        \includegraphics[width=\linewidth, height=2.0cm]{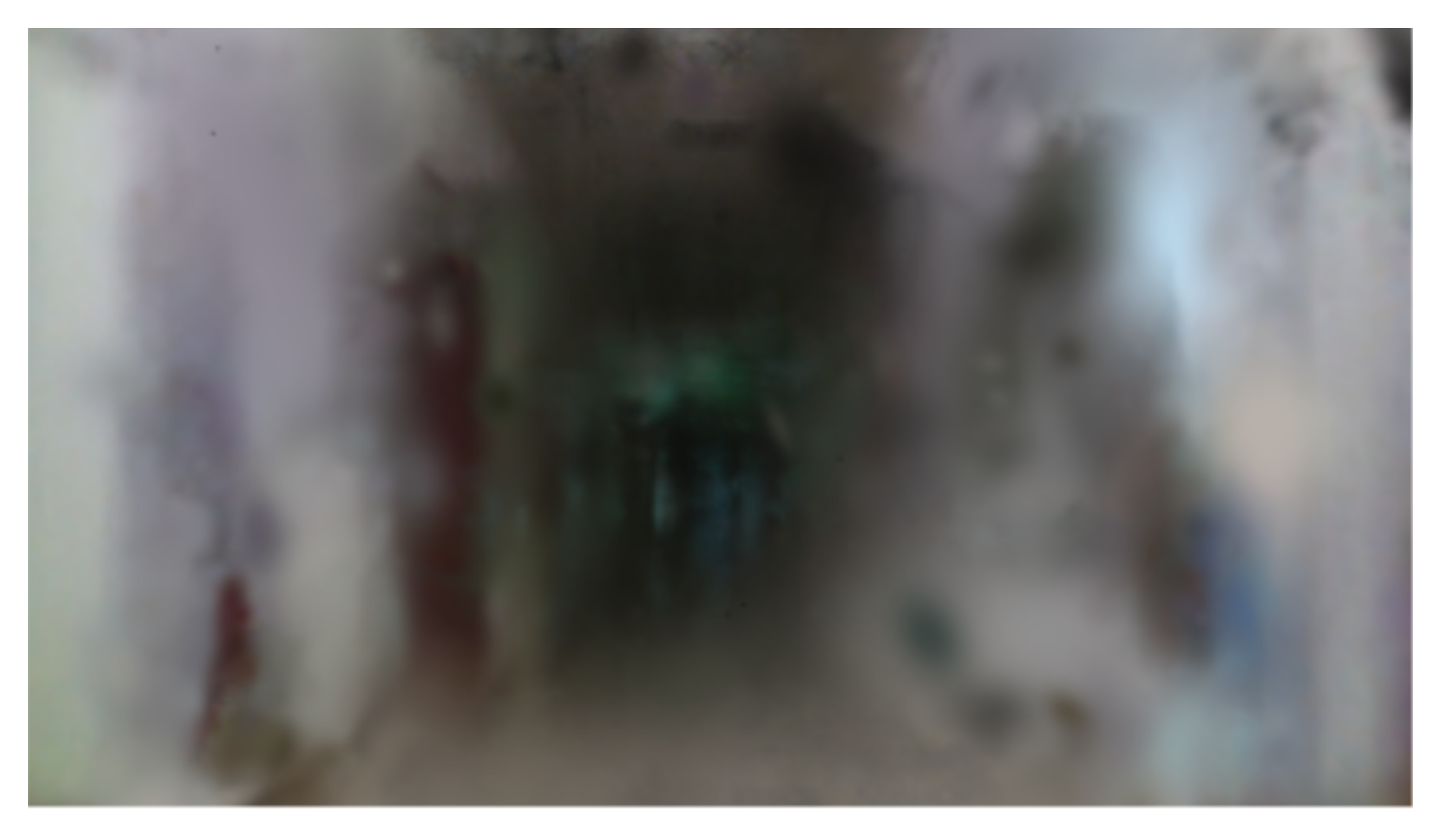}
        \caption{GS ICP SLAM}
    \end{subfigure}

    \vspace{2mm}

    \begin{subfigure}{0.48\columnwidth}
        \centering
        \includegraphics[width=\linewidth, height=2.0cm]{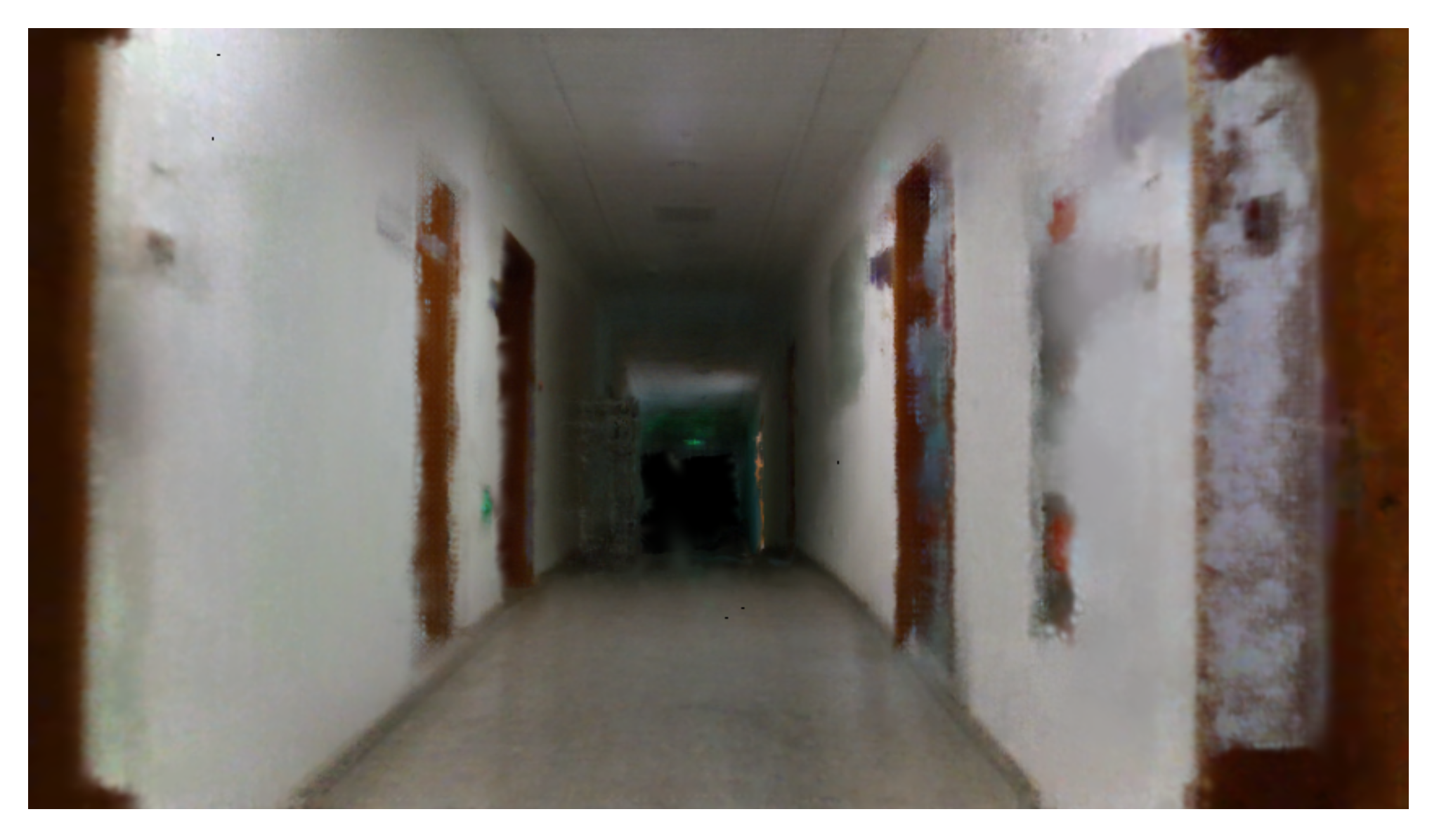}
        \caption{Spectral GS-SLAM}
    \end{subfigure}
    \begin{subfigure}{0.5\columnwidth}
        \centering
        \includegraphics[width=\linewidth, height=2.0cm]{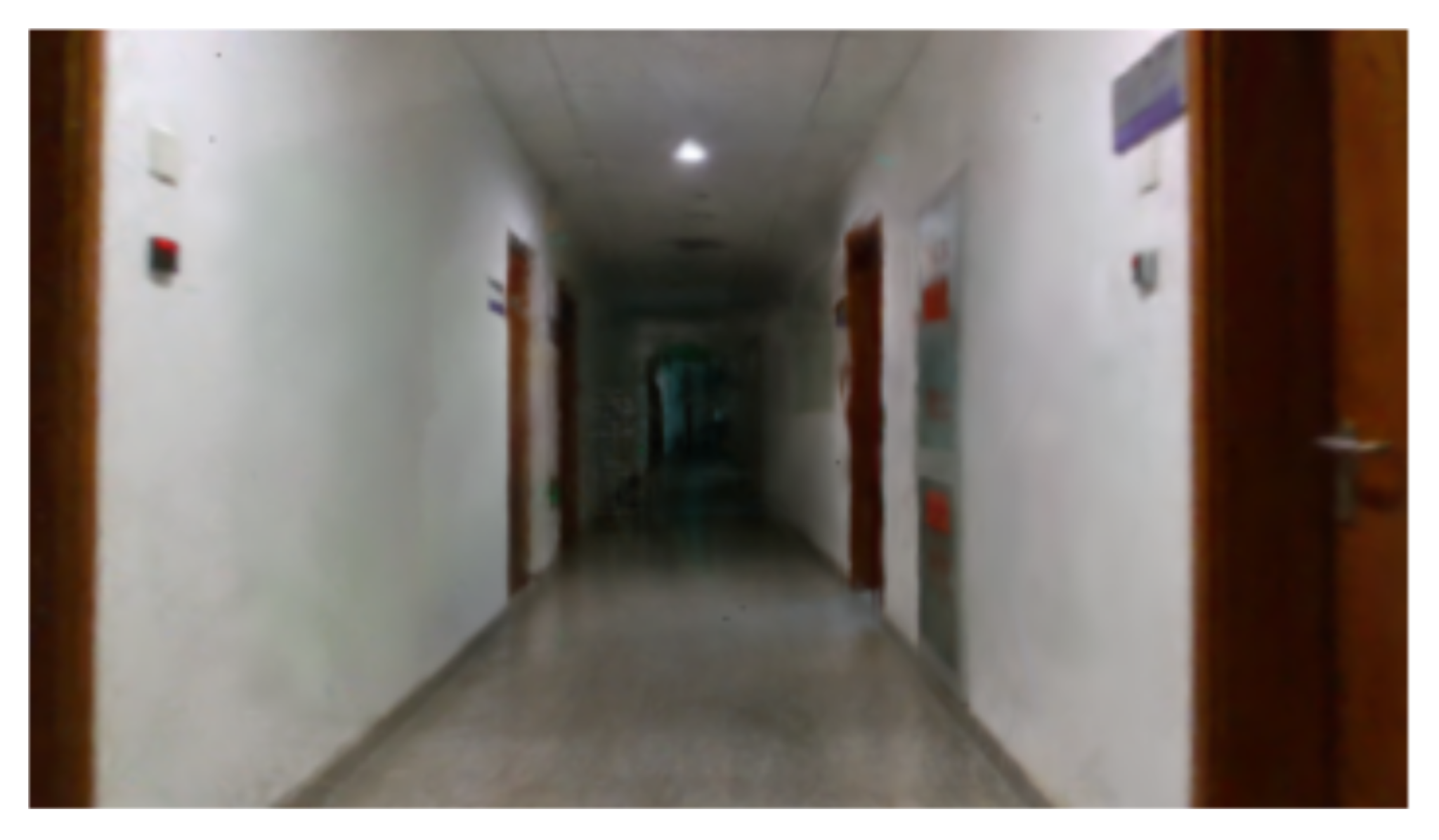}
        \caption{CR-GS SLAM (Ours)}
    \end{subfigure}

    \caption{Corridor 1-4, frame 1000, rendering quality comparison}
    \label{fig:rendering_corridor}
\end{figure}

\paragraph{Tracking Accuracy}
Table \ref{tab:rmse_comparison} reports the camera tracking accuracy on the TUM RGB-D and OpenLoris datasets. On the non-degenerate sequences (\textit{Desk}, \textit{FR2 XYZ} and \textit{FR3 Long}) feature-based and rendering-based methods achieve the highest accuracy, while CR-GS SLAM performs comparably to GS-ICP SLAM. In structureless sequences (NS-T), GS-ICP SLAM drifts significantly because G-ICP slides along the unconstrained direction of the flat scene. Our cluster-robust correction refines this drift, through the cross-source consistency check, and downweights G-ICP in those directions, reducing the error up to 54 times (in NS-T Near Val.). In those sequences, texture is the main information left, therefore, feature-based methods achieve the highest performances, despite that our method maintains strong accuracy and is ranked among the top three. In textureless scenes (S-NT) the trend is inverted. Feature-based methods, not having enough visual texture to track against, fail in every sequence, while our method and other geometry based solutions are able to keep robust tracking. Overall, among the methods evaluated on all TUM RGB-D dataset sequences, CR-GS SLAM and SplaTAM are the only ones whose tracking error stays below 10 cm, whereas other methods fail or drift by more than 25 cm at least in one. On the long OpenLORIS corridor sequences our method achieves the lowest error, showing robustness in presence of weak geometry, reflective surfaces and white walls. Compared to GS-ICP SLAM, our system reduces the accuracy error by up to a factor of 3.3. 

\noindent \textbf{Rendering Performance.} Table~\ref{tab:rendering} reports view synthesis results. On the TUM RGB-D dataset, our method achieves competitive rendering quality, consistently ranking among the top three best results. On the OpenLORIS corridors, our method achieves the best PSNR and SSIM on all three sequences.

Since CR-GS SLAM uses the same mapper as GS-ICP SLAM, differences between the two reflect the quality of the estimated poses. On geometrically degenerate sequences, the OpenLORIS corridors and the RGB-D TUM no-structure (NS-T), GS-ICP SLAM struggles in keeping reliable track, and its inconsistent poses corrupts its map. Our implementation, with a more robust tracker, allows the mapper to produce more visually consistent representations (Fig. \ref{fig:rendering_corridor}). On the textureless (S-NT) sequences, where both systems track reliably, the two perform similarly in PSNR and SSIM, with a slightly higher LPIPS for our method. 

Finally, computational feasibility on limited laptop hardware is an important consideration when running online SLAM systems (see Section \ref{runtime_analysis}). VarSplat often achieves higher rendering quality on TUM sequences where it completes successfully, but at substantially greater computational cost (Tab.~\ref{tab:fps_comparison}).

\subsection{Information Consistency Analysis} \label{sec:info_consistency_analysis}

\begin{figure}
    \centering
    \includegraphics[width=1.0\linewidth]{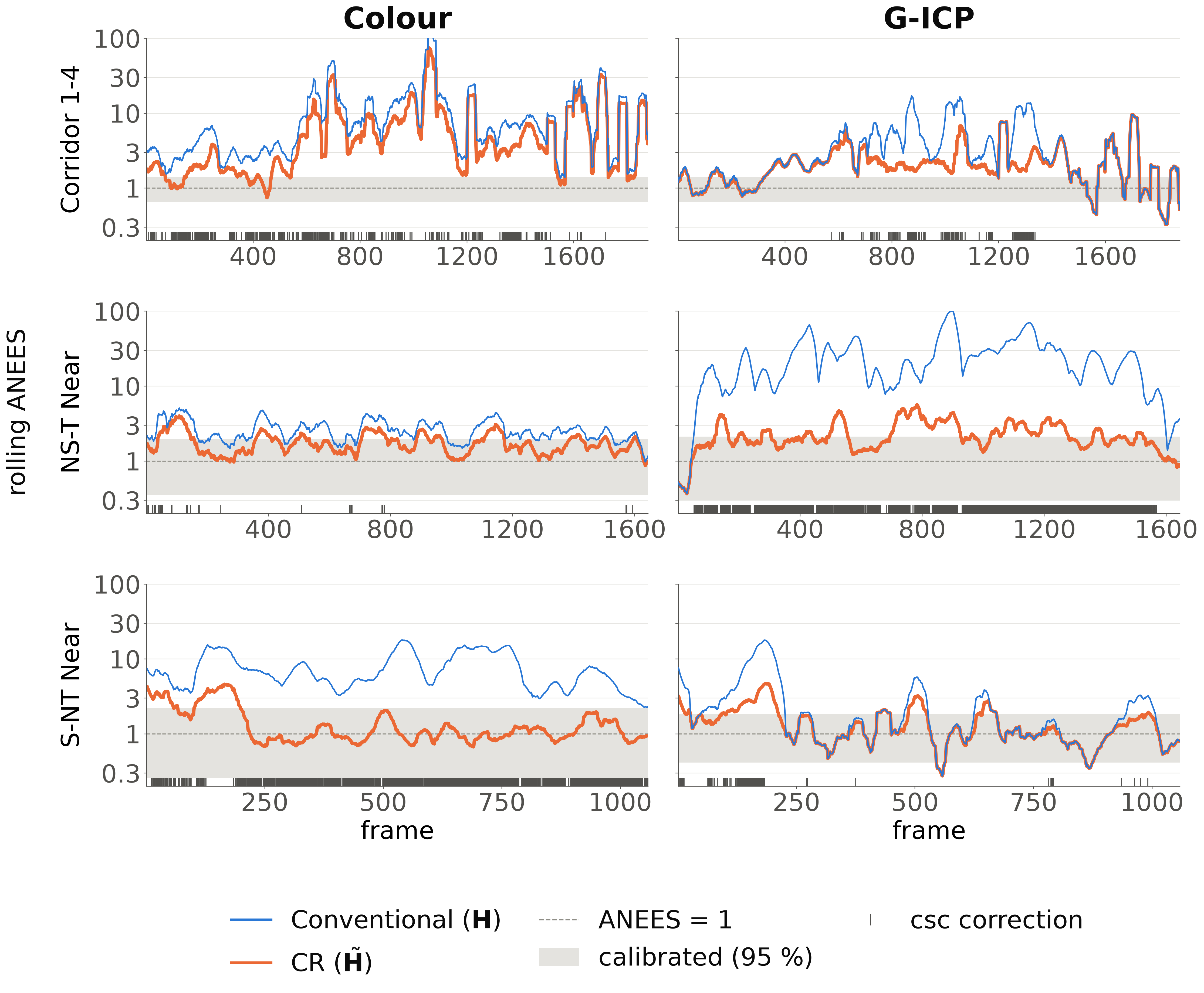}
    \caption{Temporal evolution of the ANEES honesty metrics on the conventional Hessian $H$ and the modified $\Tilde{H}$ in three representative sequences}
    \label{fig:obs_analysis}
\end{figure}

Figure \ref{fig:obs_analysis} evaluates the consistency of the conventional, $\mathbf H$, and corrected, $\tilde{\mathbf H}$, information matrices, with the observed registration errors over time. For each source and each frame we compute the 6-DoF NEES of the term's estimate under conventional information, $H_m$ and under cluster robust information $\Tilde{H_m}$. The rolling average (ANEES) is plotted for three representative runs. A calibrated term has ANEES close to 1.

In the structureless sequence (NS-T Near) the conventional G-ICP information is severely over-confident. The cluster-robust correction downweights it by about an order of magnitude, making the ANEES closer to its calibrated value 1. The color term, which remains informative in this textured scene, is mildly overconfident and is corrected less. The textureless sequence (S-NT Near) shows the opposite behavior. While G-ICP information is left largely untouched, the photometric term is corrected significantly. The long corridor (corridor1-4) is the hardest case. The photometric term is over-confident throughout the sequence, the correction lowers its ANEES but does not remove the over-confidence, this may be attributed to the reflections present all over the sequence. For G-ICP, it is interesting to note the behavior of the corrected information between frame 600 and 1500, while the camera traverses the long corridor. Here, the ANEES is reduced compared to the conventional value and stays around 2 and 3. Since an error shared by all the G-ICP residuals is invisible to the tiles, this behavior is attributed to the cross-source consistency check acting where G-ICP degenerates along the corridor.

\subsection{Ablation Studies}

\begin{table*}[h!]
\centering
\caption{ATE RMSE [m] $\downarrow$ (median over 5 runs) for each ablation. Best values per sequence in bold.}
\label{tab:ablation_ate}
\resizebox{\textwidth}{!}{%
\begin{tabular}{lcccccccccccccc}
\toprule
Variant & \shortstack{FR1\\Desk} & \shortstack{FR2\\XYZ} & \shortstack{FR3\\Long Office} & \shortstack{NS-T\\Near} & \shortstack{NS-T\\Far} & \shortstack{NS-T Near\\Val.} & \shortstack{NS-T Far\\Val.} & \shortstack{S-NT\\Near} & \shortstack{S-NT\\Far} & \shortstack{S-NT Near\\Val.} & \shortstack{S-NT Far\\Val.} & \shortstack{Corridor\\1-2} & \shortstack{Corridor\\1-3} & \shortstack{Corridor\\1-4} \\
\midrule
\textbf{Full} & 0.0562 & 0.0201 & 0.0515 & 0.0480 & 0.0698 & 0.0351 & 0.0870 & 0.0616 & 0.0414 & 0.0883 & 0.0398 & \textbf{9.5315} & 4.9919 & 3.6262 \\
\midrule
w/o color & 0.0643 & 0.0374 & 0.1455 & 1.9686 & 1.3195 & 2.0874 & 1.6355 & \textbf{0.0314} & \textbf{0.0264} & \textbf{0.0318} & \textbf{0.0253} & 12.9438 & 10.8157 & 9.7462 \\
w/o GICP & 1.5217 & 0.7680 & 1.6943 & 2.8974 & 1.0609 & 3.4086 & 2.2071 & 1.8508 & 3.1044 & 3.1844 & 3.0250 & 17.1175 & 9.1757 & 7.8700 \\
w/o prior & \textbf{0.0357} & 0.0218 & 0.0480 & \textbf{0.0395} & 0.0728 & \textbf{0.0322} & 0.1201 & 0.1332 & 0.0424 & 0.2035 & 0.0362 & 10.4265 & 5.7669 & 5.1738 \\
w/o CR & 0.0479 & 0.0221 & 0.0702 & 1.1709 & 0.2126 & 0.0391 & 0.1792 & 0.2090 & 0.1279 & 0.2196 & 0.1272 & 10.7207 & 5.4005 & 3.2352 \\
w/o CR color & 0.0488 & 0.0220 & 0.0498 & 0.0548 & 0.1885 & 0.0350 & 0.1962 & 0.2659 & 0.1508 & 0.3115 & 0.1511 & 9.5913 & \textbf{4.6186} & \textbf{2.9638} \\
w/o CR GICP & 0.0480 & \textbf{0.0195} & 0.0473 & 1.9000 & 0.1112 & 1.7757 & 0.1050 & 0.0529 & 0.0347 & 0.0994 & 0.0354 & 10.7322 & 6.8794 & 5.9150 \\
w/o tile color & 0.0474 & 0.0206 & 0.0581 & 0.0844 & 0.0884 & 0.0380 & 0.0795 & 0.1546 & 0.0687 & 0.2176 & 0.0684 & 9.6883 & 4.6514 & 3.3791 \\
w/o tile GICP & 0.0544 & 0.0200 & 0.0608 & 0.0696 & 0.0812 & 0.0339 & \textbf{0.0740} & 0.0840 & 0.0425 & 0.1188 & 0.0386 & 9.7349 & 5.2299 & 4.0961 \\
w/o CSC color & 0.0442 & 0.0208 & 0.0525 & 0.0826 & 0.1581 & 0.0396 & 0.1025 & 0.1558 & 0.0599 & 0.2229 & 0.0891 & 9.9133 & 5.1459 & 3.2590 \\
w/o CSC GICP & 0.0501 & 0.0196 & \textbf{0.0451} & 1.8829 & \textbf{0.0616} & 1.8517 & 0.1091 & 0.0526 & 0.0338 & 0.1604 & 0.0356 & 11.0687 & 6.7636 & 5.6812 \\
w/o GM & -- & 0.0221 & 0.0563 & 0.0678 & 0.0853 & 0.0398 & 0.1101 & 0.0514 & 0.0396 & 0.0859 & 0.0407 & 9.7103 & 5.7048 & 4.3047 \\
\bottomrule
\end{tabular}}
\vspace{1mm}
\begin{minipage}{\textwidth}
\scriptsize
NS: No Structure; S: Structure; T: Texture; NT: No Texture;
Val.: Validation; OOM: Out of memory; FAIL: Failed; CR: Cluster-Robust; CSC: Cross-Source Consistency GM: Geman McClure.
\end{minipage}
\end{table*}

\begin{figure}
    \centering
    \includegraphics[width=1.0\linewidth]{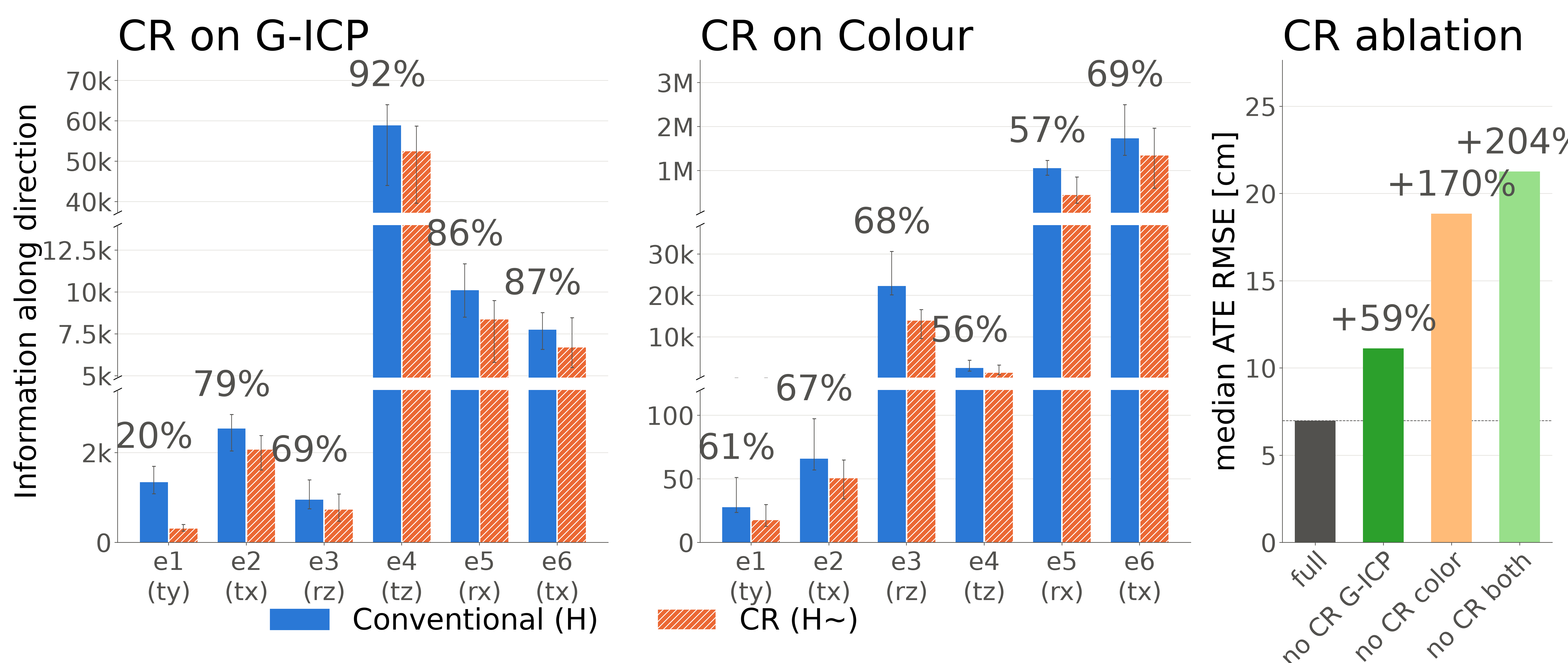}
    \caption{Per direction comparison of H and $\Tilde{H}$ on the nostructure\_texture\_far sequence. On the left $H_g$ vs $\Tilde{H}_g$, in the center $H_c$ vs $\Tilde{H}_c$, on the right the ablation study conducted by iteratively removing the Cluster-Robust (CR) step.}
    \label{fig:abl_study}
\end{figure}

The previous section showed that the proposed Cluster-robust correction effectively reduces the over-confidence of each term. Table \ref{tab:ablation_ate} evaluates whether this or other components are needed to improve tracking. An ablation study was conducted by removing one component at a time. We grouped the results based on the degeneracy: structureless, textureless, OpenLORIS corridor and non-degenerate sequences. 

No single variant is the best everywhere. Our method (\textit{full} variant) is not the most accurate on every sequence, but it presents the best trade-off, since it is the only configuration maintaining an ATE RMSE below 10 cm across all evaluated TUM sequences. Each correction acts where a specific term degenerates, so removing it mainly affects one family of sequences. On the structureless sequences, removing the Cluster-Robust correction (CR) on the G-ICP term (\textit{w/o CR GICP} variant) increases the error significantly, since G-ICP slides unconstrained along the plane. On the textureless sequences the roles swap: removing CR on color (\textit{w/o CR color} variant) increases the error by 3.8 times (on average), while removing CR on G-ICP has almost no effect.  Moreover, in the textureless sequences, removing the color term entirely (\textit{w/o color} variant) gives the best results. Even after CR the photometric term carries residual weight that might wrongly influence the pose estimation.

Figure \ref{fig:abl_study} shows the ablation study conducted on the NS-T Far sequence. For the geometric term, the weakest direction $e_1$ is poorly observable and it is where CR acts most: on the frame where it is triggered, G-ICP keeps only 20 \% of its information. This is an expected behavior on a planar scene, where G-ICP reports a well-constrained solution along a direction it cannot observe. The photometric term is reduced more uniformly, keeping 56-69\% in every direction. This is consistent with correlated errors within image tiles, such as residuals along a shared texture edge. The ablation on this sequence shows that removing the CR correction would lead to an increased error.

\subsection{Runtime Analysis} \label{runtime_analysis}

Table \ref{tab:fps_comparison} shows the runtime analyses of the evaluated system. The joint estimation adds a little overhead to GS-ICP SLAM, lowering its median frame rate from 39.42 to 26.9 FPS. Thus, our method runs close to 30 Hz, the camera rates, on a laptop hardware, while maintaining robust tracking in degenerate scenes.

\begin{table}[h!]
\centering
\caption{Time comparison (FPS)}
\label{tab:fps_comparison}
\scriptsize
\setlength{\tabcolsep}{4pt}
\renewcommand{\arraystretch}{1.15}
\resizebox{\linewidth}{!}{%
\begin{tabular}{lcccc}
\toprule
\textbf{Metric}
& \textbf{VarSplat}
& \textbf{Spectral GS-SLAM}
& \textbf{GS-ICP SLAM}
& \textbf{CR-GS SLAM (Ours)} \\
\midrule
Mean FPS
& 0.2455 & 39.87 & 41.09 & 28.21 \\

Median FPS
& 0.2350 & 38.59 & 39.42 & 26.85 \\
\bottomrule
\end{tabular}%
}
\end{table}

%\vspace{-0.5cm}
\section{Conclusions}
\label{sec:conclusions}

We presented CR-GS SLAM, a robust RGB-D Gaussian Splatting SLAM tracking framework that jointly optimizes geometric and photometric residuals with a motion prior. Our approach combines Geman–McClure robust estimation with cluster-robust covariance analysis to improve tracking reliability under correlated observations and geometric degeneracy. Experiments demonstrate improved accuracy over existing Gaussian Splatting SLAM methods, particularly in challenging environments with weak geometric constraints. A discussion of limitations and future research directions is provided in the supplementary material.
{
    \small
    \bibliographystyle{ieeenat_fullname}
    \bibliography{main}
}

\clearpage
\maketitlesupplementary

This supplementary material provides additional methodological and implementation details, together with quantitative and qualitative results.

\section{Further Methodology Details}

\begin{figure}[h!]
    \centering
    \includegraphics[width=1.0\linewidth]{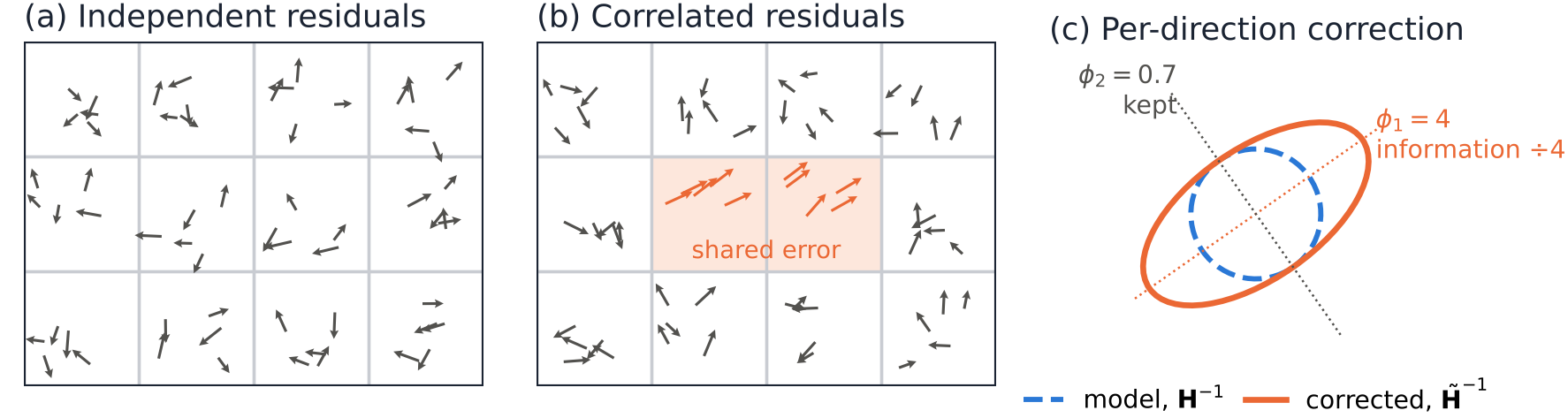}
    \caption{Visual representation of the residual distribution in a frame. On the left, independent residual errors, as assumed when interpreting the conventional Gauss-Newton Hessian as an information matrix, in the center a correlated distribution where residuals share errors. On the right the correction introduced by the proposed method.}
    \label{fig:residuals_img}
\end{figure}

As described in section \ref{sec:cluster_robust}, in degenerate scenes neighboring residuals often share errors from map patches, depth bias or reflections. As a result, the Hessian $ \mathbf H_m$ might overstate how much the data constrain the pose. The proposed system corrects this by clustering the residuals into image tiles and computing the score covariance $\mathbf B_m$ (see Fig. \ref{fig:residuals_img}). This section details  the CR2 small sample correction and the history-based normalization that makes the comparison meaningful for the G-ICP term.

\paragraph{CR2 small-sample correction}
For each term $m$, the Jacobian $\bar{\mathbf{J}}_m$ and the residual rows $\bar{\mathbf{r}}_m$
are grouped by the image tile $\ell$ of their pixel. The residuals are taken at the term's own optimum pose.

Since the pose is fitted to the same residuals, they are smaller than the true errors, especially in tiles that carry a large share of the information along a direction. Using row residuals would therefore underestimate $\mathbf B_m$. The CR2 correction \cite{bell2002bias} rescales the residuals of each tile: $\tilde{\mathbf{r}}_\ell = (\mathbf{I}-\mathbf{P}_{\ell\ell})^{-1/2}\hat{\mathbf{r}}_\ell$, with
$\mathbf{P}_{\ell\ell} = \bar{\mathbf{J}}_\ell\mathbf{H}_m^{-1}\bar{\mathbf{J}}_\ell^\top$ and
$\hat{\mathbf{r}}_\ell$ the residuals at the term's own optimum.

\paragraph{G-ICP history normalization}
For the geometric term, the normalized covariances are much larger than the actual residual scatter. Consequently, the geometric design effect stays well below one and an absolute comparison of $\mathbf B_g$ with $\mathbf H_g$ would not have the desired effect. Therefore, the system measures tile correlation relative to its typical level in the considered sequence, rather than against one as for the photometric term. 

For each frame the largest geometric design effect is computed:
\begin{equation}
    \psi_k = \lambda_{\max}(\mathbf{H}_g^{-1/2}\mathbf{B}_g\mathbf{H}_g^{-1/2})
\end{equation}
Over the last $N_w = 50$ frames, we compute the median $\mu_k$ and the spread $\sigma_k$ (scaled MAD) of $\log\psi$, and set the threshold $\theta_k=\exp(\mu_k + 3\sigma_k)$, a value that ordinary frames of the sequence rarely exceed. The geometric score covariance is then divided by this threshold, $\mathbf B_g/\theta_k$. This method ensures that G-ICP is down-weighted only in the directions its tile correlation is abnormally high for the sequence.

\section{Further Implementation Details}

The proposed method keeps the parameters of GS-ICP SLAM \cite{10.1007/978-3-031-72764-1_11} at their original values and introduces the parameters listed in Table \ref{tab:params}. The same values are used on TUM RGB-D, OpenLORIS and Replica, without any sequence-specific tuning. The parameters can be grouped by component: the motion prior, the G-ICP registration, the photometric term, the Geman--McClure robust losses, the cluster-robust correction and the cross-source consistency check. The cluster-robust correction uses separate tile sizes for the two terms. The photometric residuals are denser than the G-ICP source points, so their tiles are larger. The effect of the more significant parameters is analyzed in Sec. \ref{sec:sensitivity}.

\begin{table}[h]
\centering
\caption{Parameters used in all experiments.}
\label{tab:params}
\scriptsize
\begin{tabular}{llc}
\toprule
Component & Parameter & Value \\
\midrule
Motion prior            & velocity window $N_v$                         & $10$ \\
G-ICP                   & coarse correspondence distance $d_{max}$         & $0.10$ m \\

Robust loss             & Geman--McClure scale $k_g$ / $k_c$            & $7.28$ / $3.79$ \\
Cluster-robust tiles    & photometric tile (finest level)               & $16$\,px \\
                        & geometric (G-ICP) tile                        & $8$\,px \\
History normalization   & window $N_w$ & $50$ \\
Cross-source check      & $\chi^2_{\mathrm{CSC_g}}$ / $\chi^2_{\mathrm{CSC_c}}$ & $16.81$ / $12.59$ \\
Photometric term        & pyramid levels & $4$ \\
\bottomrule
\end{tabular}
\end{table}

\section{Additional Results}

\begin{table}[h!]
\centering
\caption{RMSE (cm) comparison on Replica. The best, second-best, and third-best results are highlighted in \colorbox[HTML]{b8e0bc}{\textbf{green}}, \colorbox[HTML]{fdf6b4}{\textbf{yellow}}, and \colorbox[HTML]{ffdcc0}{\textbf{orange}}, respectively.}
\label{tab:rmse_replica_comparison}
\scriptsize
\setlength{\tabcolsep}{3pt}
\renewcommand{\arraystretch}{1.15}
\setlength{\extrarowheight}{1.5pt}
\newcommand{\thickrule}{\noalign{\hrule height 0.08em}}  
\newcommand{\thinrule}{\noalign{\hrule height 0.05em}}  
\resizebox{\linewidth}{!}{%
\begin{tabular}{lcccccccc!{\vrule width 0.5pt}c}
\thickrule
\textbf{Method}
& \textbf{room0}
& \textbf{room1}
& \textbf{room2}
& \textbf{office0}
& \textbf{office1}
& \textbf{office2}
& \textbf{office3}
& \textbf{office4}
& \textbf{Avg.}\\
\thinrule
\multicolumn{10}{c}{\textit{Photometric Error -- Non-Real-Time Methods}} \\
\thinrule
SplaTAM~\cite{keetha2024splatam}
& 0.29 & 0.35 & 0.28 & 0.49 & 0.21 & 0.31 & 0.34 & 0.57 & 0.36\\
MonoGS~\cite{monogs}
& 0.48 & 0.36 & 0.34 & 0.44 & 0.52 & 0.23 & \second{0.16}& 2.53 & 0.63\\
VarSplat~\cite{Tran_2026_CVPR}
& \third{0.20}& \third{0.23}& \third{0.19}& 0.26 & \third{0.15}& 0.34 & \best{0.15}& 0.35 & \third{0.23}\\
\thinrule
\multicolumn{10}{c}{\textit{Feature-Based Methods}} \\
\thinrule
ORB-SLAM3~\cite{orbslam3}
& 0.56 & 0.43 & 0.40 & 0.90 & 0.67 & 1.55 & 0.96 & 2.29 & 0.97 \\
\thinrule
\multicolumn{10}{c}{\textit{ICP-Based Methods}} \\
\thinrule
GS-ICP-SLAM~\cite{10.1007/978-3-031-72764-1_11}
& \best{0.15}& \best{0.16}& \second{0.12}& \second{0.18}& \best{0.12}& \best{0.17}& \best{0.15}& \third{0.25}& \best{0.16}\\
Spectral GS-SLAM~\cite{tan2026spectral}
& \best{0.15}& \best{0.16}& \best{0.10}& \third{0.19}& \best{0.12}& 0.57 & 0.47 & \best{0.19} & 0.24\\
Dual Covariance~\cite{tan2026dualcovariancegaussiansplatting}
& \second{0.16}& \second{0.17}& 0.36 & \best{0.16}& \second{0.13}& \second{0.18}& \third{0.20}& \second{0.22} & \second{0.20}\\
CR-GS SLAM (Ours)
& \best{0.15}& 0.30 & \second{0.12}& \second{0.18}& 0.17 & \third{0.20}& 0.35 & \best{0.19} & \second{0.20}\\
\thickrule
\end{tabular}%
}
\end{table}

This section reports additional qualitative and quantitative results: the full tracking results on the Replica \cite{replica19arxiv} dataset and a novel-view synthesis comparison on the TUM \cite{sturm12iros} and OpenLORIS \cite{shi2019openlorisscene} sequences from the main paper. 

\subsection{Replica}

\paragraph{Set up}
On the Replica dataset, CR-GS SLAM is evaluated against three non real-time methods, SplaTAM \cite{keetha2024splatam}, MonoGS \cite{monogs} and VarSplat \cite{Tran_2026_CVPR}; one feature-based method, ORB-SLAM3 \cite{orbslam3}; and three ICP-based methods, GS-ICP SLAM \cite{10.1007/978-3-031-72764-1_11}, Spectral GS-SLAM \cite{tan2026spectral} and Dual Covariance GS-SLAM \cite{tan2026dualcovariancegaussiansplatting}. GS-ICP SLAM was run on the same laptop used for our method, in its unlimited mode. For the remaining methods we report the published results: SplaTAM, MonoGS and Spectral GS-SLAM from \cite{tan2026spectral}, ORB-SLAM3 and Dual Covariance GS-SLAM from \cite{tan2026dualcovariancegaussiansplatting} and VarSplat from \cite{Tran_2026_CVPR}. Our method uses the same default parameters used on TUM and OpenLORIS sequences (Table \ref{tab:params}) without any dataset-specific tuning. For both CR-GS SLAM and GS-ICP SLAM, the results reported are the median RMSE over five runs.
 
\paragraph{Replica results}

Table \ref{tab:rmse_replica_comparison} reports the tracking accuracy on the eight Replica sequences \cite{replica19arxiv}. Replica is a synthetic dataset with noise-free depth and well structured and well textured rooms, so none of the degeneracies targeted in this paper occur. In those conditions, all ICP-based methods reach millimetric accuracy, and the differences between them are on the order of one millimeter.

Our method achieved a mean RMSE of approximately $0.20$ cm, comparable to Dual Covariance, close to GS-ICP SLAM ($0.16$ cm) and lower than Spectral-GS SLAM ($0.24$ cm) and VarSplat ($0.23$ cm). These results show that, when the conventional information is already reliable, the cluster-robust correction does not degrade tracking.

\subsection{Novel-View synthesis}

\begin{figure*}[t]
    \centering
    \noindent
    \begin{minipage}[c]{0.10\textwidth}
        \mbox{}
    \end{minipage}
    \begin{subfigure}[c]{0.215\textwidth}
        \centering
        \makebox[\linewidth][c]{\small GS-ICP-SLAM}
    \end{subfigure}
    \begin{subfigure}[c]{0.215\textwidth}
        \centering
        {\small Spectral GS-SLAM}
    \end{subfigure}
    \begin{subfigure}[c]{0.215\textwidth}
        \centering
        \makebox[\linewidth][c]{\small CR-GS SLAM (Ours)}
    \end{subfigure}
    \begin{subfigure}[c]{0.215\textwidth}
        \centering
        \makebox[\linewidth][c]{\small GT}
    \end{subfigure}

    \vspace{0.3mm}

    \noindent
    \begin{minipage}[c]{0.10\textwidth}
        \centering
        \scriptsize\textbf{FR1 Desk (frame 100)}
    \end{minipage}
    \begin{subfigure}[c]{0.215\textwidth}
        \includegraphics[width=\linewidth,height=2.8cm]{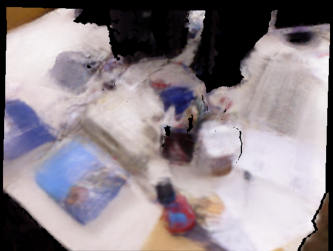}\par
        \centering
        {\scriptsize PSNR: 17.26}
    \end{subfigure}
    \begin{subfigure}[c]{0.215\textwidth}
        \includegraphics[width=\linewidth,height=2.8cm]{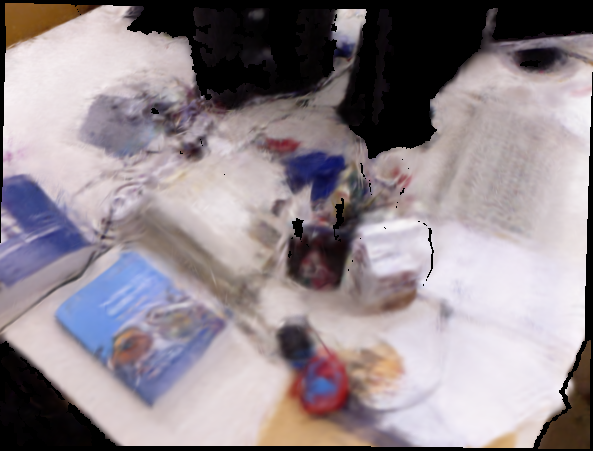}\par
        \centering
        {\scriptsize PSNR: 17.39}
    \end{subfigure}
    \begin{subfigure}[c]{0.215\textwidth}
        \includegraphics[width=\linewidth,height=2.8cm]{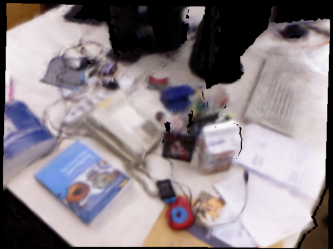}\par
        \centering
        {\scriptsize PSNR: 18.74}
    \end{subfigure}
    \begin{subfigure}[c]{0.215\textwidth}
        \includegraphics[width=\linewidth,height=2.8cm]{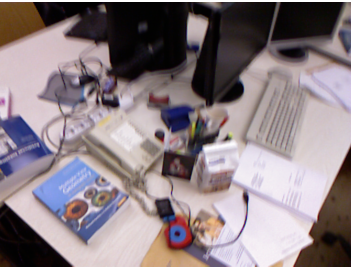}\par
        \centering
        {\scriptsize\phantom{PSNR: 00.00}}
    \end{subfigure}

    \vspace{1mm}

    \noindent
    \begin{minipage}[c]{0.10\textwidth}
        \centering
        \scriptsize\textbf{FR2 XYZ (frame 100)}
    \end{minipage}
    \begin{subfigure}[c]{0.215\textwidth}
        \includegraphics[width=\linewidth,height=2.8cm]{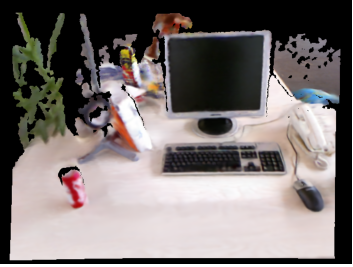}\par
        \centering
        {\scriptsize PSNR: 21.16}
    \end{subfigure}
    \begin{subfigure}[c]{0.215\textwidth}
        \includegraphics[width=\linewidth,height=2.8cm]{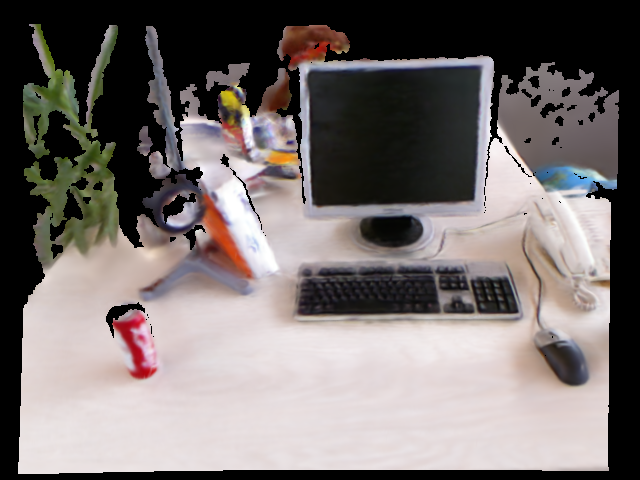}\par
        \centering
        {\scriptsize PSNR: 20.94}
    \end{subfigure}
    \begin{subfigure}[c]{0.215\textwidth}
        \includegraphics[width=\linewidth,height=2.8cm]{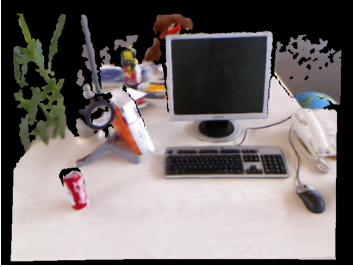}\par
        \centering
        {\scriptsize PSNR: 22.85}
    \end{subfigure}
    \begin{subfigure}[c]{0.215\textwidth}
        \includegraphics[width=\linewidth,height=2.8cm]{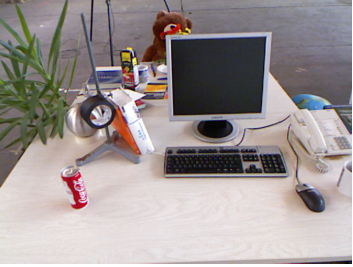}\par
        \centering
        {\scriptsize\phantom{PSNR: 00.00}}
    \end{subfigure}

    \vspace{1mm}

    \noindent
    \begin{minipage}[c]{0.10\textwidth}
        \centering
        \scriptsize\textbf{FR3 Long Office (frame 100)}
    \end{minipage}
    \begin{subfigure}[c]{0.215\textwidth}
        \includegraphics[width=\linewidth,height=2.8cm]{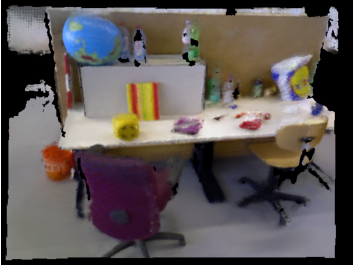}\par
        \centering
        {\scriptsize PSNR: 18.89}
    \end{subfigure}
    \begin{subfigure}[c]{0.215\textwidth}
        \includegraphics[width=\linewidth,height=2.8cm]{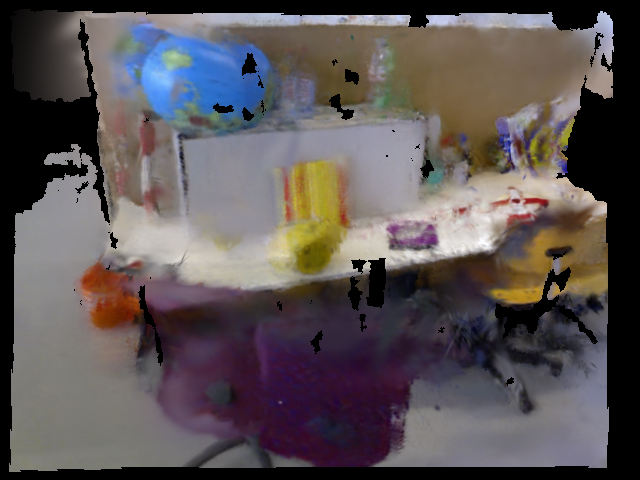}\par
        \centering
        {\scriptsize PSNR: 17.63}
    \end{subfigure}
    \begin{subfigure}[c]{0.215\textwidth}
        \includegraphics[width=\linewidth,height=2.8cm]{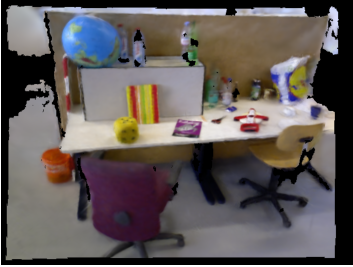}\par
        \centering
        {\scriptsize PSNR: 20.94}
    \end{subfigure}
    \begin{subfigure}[c]{0.215\textwidth}
        \includegraphics[width=\linewidth,height=2.8cm]{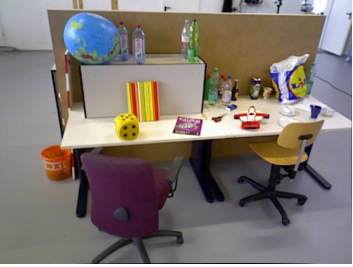}\par
        \centering
        {\scriptsize\phantom{PSNR: 00.00}}
    \end{subfigure}

    \caption{Visual comparison of rendering quality on non degenerate TUM RGB-D sequences. PSNR values are averaged over the full sequence.}
    \label{fig:rendering_tum}
\end{figure*}

\begin{figure*}[t]
    \centering

    \noindent
    \begin{minipage}[c]{0.10\textwidth}
        \mbox{}
    \end{minipage}
    \begin{subfigure}[c]{0.215\textwidth}
        \centering
        \makebox[\linewidth][c]{\small GS-ICP-SLAM}
    \end{subfigure}
    \begin{subfigure}[c]{0.215\textwidth}
        \centering
        {\small Spectral GS-SLAM}
    \end{subfigure}
    \begin{subfigure}[c]{0.215\textwidth}
        \centering
        \makebox[\linewidth][c]{\small CR-GS SLAM (Ours)}
    \end{subfigure}
    \begin{subfigure}[c]{0.215\textwidth}
        \centering
        \makebox[\linewidth][c]{\small GT}
    \end{subfigure}

    \vspace{0.3mm}

    \noindent
    \begin{minipage}[c]{0.10\textwidth}
        \centering
        \scriptsize\textbf{NS-T Near (frame 800)}
    \end{minipage}
    \begin{subfigure}[c]{0.215\textwidth}
        \includegraphics[width=\linewidth,height=2.8cm]{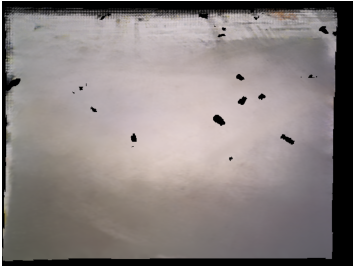}\par
        \centering
        {\scriptsize PSNR: 17.43}
    \end{subfigure}
    \begin{subfigure}[c]{0.215\textwidth}
        \includegraphics[width=\linewidth,height=2.8cm]{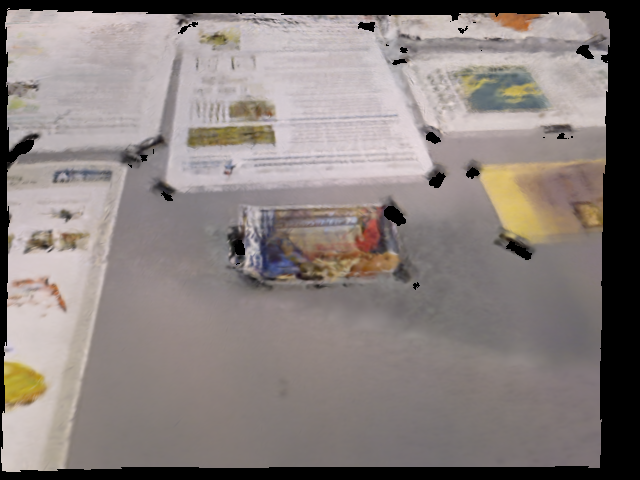}\par
        \centering
        {\scriptsize PSNR: 22.99}
    \end{subfigure}
    \begin{subfigure}[c]{0.215\textwidth}
        \includegraphics[width=\linewidth,height=2.8cm]{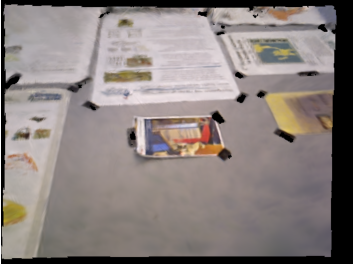}\par
        \centering
        {\scriptsize PSNR: 24.95}
    \end{subfigure}
    \begin{subfigure}[c]{0.215\textwidth}
        \includegraphics[width=\linewidth,height=2.8cm]{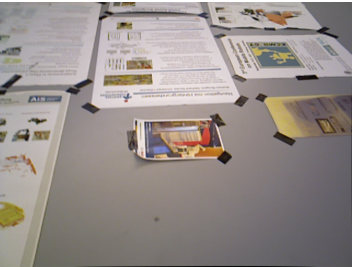}\par
        \centering
        {\scriptsize\phantom{PSNR: 00.00}}
    \end{subfigure}

    \vspace{1mm}

    \noindent
    \begin{minipage}[c]{0.10\textwidth}
        \centering
        \scriptsize\textbf{NS-T Near Val. (frame 900)}
    \end{minipage}
    \begin{subfigure}[c]{0.215\textwidth}
        \includegraphics[width=\linewidth,height=2.8cm]{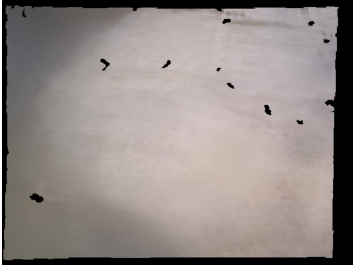}\par
        \centering
        {\scriptsize PSNR: 17.81}
    \end{subfigure}
    \begin{subfigure}[c]{0.215\textwidth}
        \includegraphics[width=\linewidth,height=2.8cm]{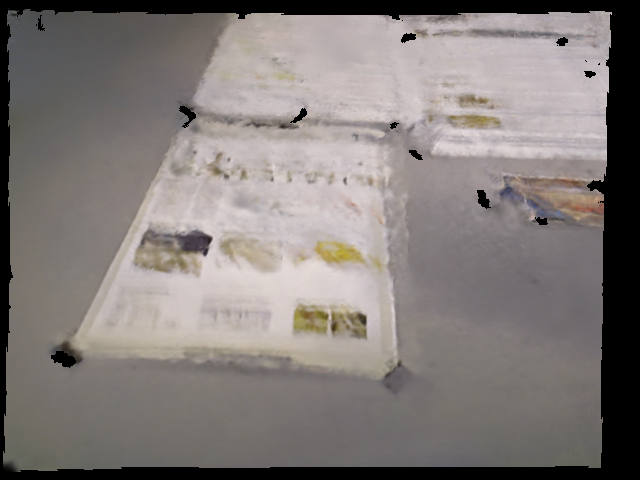}\par
        \centering
        {\scriptsize PSNR: 21.82}
    \end{subfigure}
    \begin{subfigure}[c]{0.215\textwidth}
        \includegraphics[width=\linewidth,height=2.8cm]{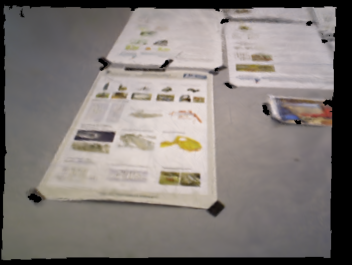}\par
        \centering
        {\scriptsize PSNR: 24.41}
    \end{subfigure}
    \begin{subfigure}[c]{0.215\textwidth}
        \includegraphics[width=\linewidth,height=2.8cm]{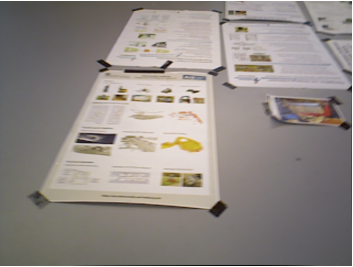}\par
        \centering
        {\scriptsize\phantom{PSNR: 00.00}}
    \end{subfigure}

    \vspace{1mm}

    \noindent
    \begin{minipage}[c]{0.10\textwidth}
        \centering
        \scriptsize\textbf{NS-T Far (frame 100)}
    \end{minipage}
    \begin{subfigure}[c]{0.215\textwidth}
        \includegraphics[width=\linewidth,height=2.8cm]{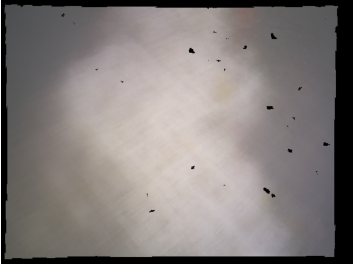}\par
        \centering
        {\scriptsize PSNR: 19.25}
    \end{subfigure}
    \begin{subfigure}[c]{0.215\textwidth}
        \includegraphics[width=\linewidth,height=2.8cm]{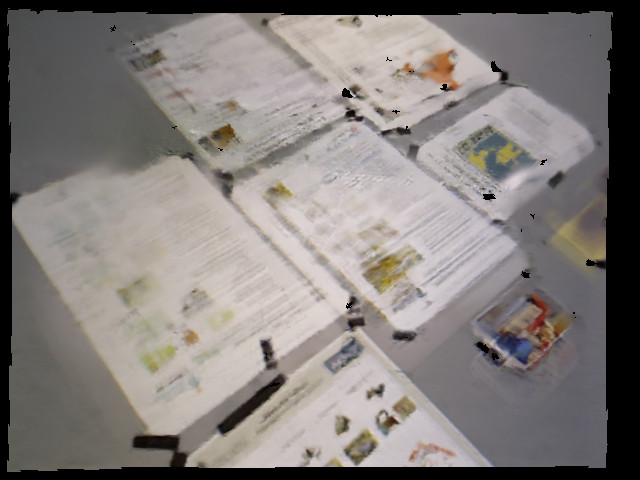}\par
        \centering
        {\scriptsize PSNR: 22.79}
    \end{subfigure}
    \begin{subfigure}[c]{0.215\textwidth}
        \includegraphics[width=\linewidth,height=2.8cm]{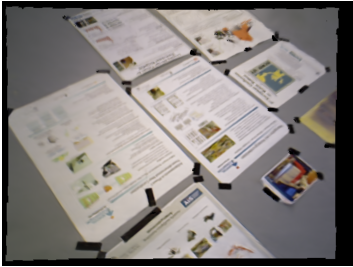}\par
        \centering
        {\scriptsize PSNR: 27.02}
    \end{subfigure}
    \begin{subfigure}[c]{0.215\textwidth}
        \includegraphics[width=\linewidth,height=2.8cm]{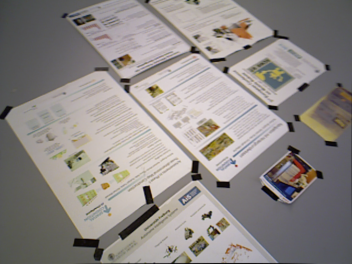}\par
        \centering
        {\scriptsize\phantom{PSNR: 00.00}}
    \end{subfigure}

    \vspace{1mm}

    \noindent
    \begin{minipage}[c]{0.10\textwidth}
        \centering
        \scriptsize\textbf{NS-T Far Val. (frame 300)}
    \end{minipage}
    \begin{subfigure}[c]{0.215\textwidth}
        \includegraphics[width=\linewidth,height=2.8cm]{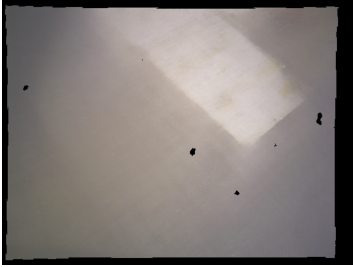}\par
        \centering
        {\scriptsize PSNR: 18.28}
    \end{subfigure}
    \begin{subfigure}[c]{0.215\textwidth}
        \includegraphics[width=\linewidth,height=2.8cm]{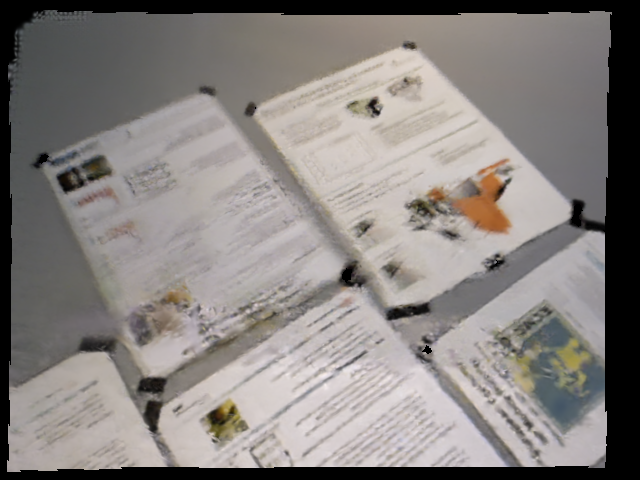}\par
        \centering
        {\scriptsize PSNR: 21.54}
    \end{subfigure}
    \begin{subfigure}[c]{0.215\textwidth}
        \includegraphics[width=\linewidth,height=2.8cm]{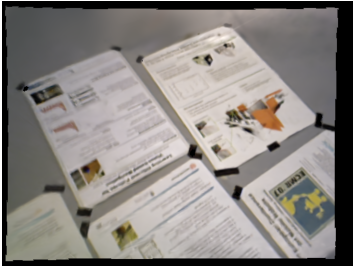}\par
        \centering
        {\scriptsize PSNR: 24.06}
    \end{subfigure}
    \begin{subfigure}[c]{0.215\textwidth}
        \includegraphics[width=\linewidth,height=2.8cm]{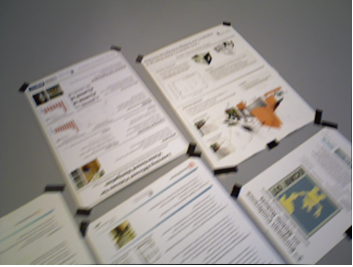}\par
        \centering
        {\scriptsize\phantom{PSNR: 00.00}}
    \end{subfigure}

    \caption{Visual comparison of rendering quality on the TUM RGB-D \textit{nostructure\_texture} NS-T sequences. PSNR values are averaged over the full sequence.}
    \label{fig:rendering_nst}
\end{figure*}

\begin{figure*}[t]
    \centering

    \noindent
    \begin{minipage}[c]{0.10\textwidth}
        \mbox{}
    \end{minipage}
    \begin{subfigure}[c]{0.215\textwidth}
        \centering
        \makebox[\linewidth][c]{\small GS-ICP-SLAM}
    \end{subfigure}
    \begin{subfigure}[c]{0.215\textwidth}
        \centering
        {\small Spectral GS-SLAM}
    \end{subfigure}
    \begin{subfigure}[c]{0.215\textwidth}
        \centering
        \makebox[\linewidth][c]{\small CR-GS SLAM (Ours)}
    \end{subfigure}
    \begin{subfigure}[c]{0.215\textwidth}
        \centering
        \makebox[\linewidth][c]{\small GT}
    \end{subfigure}

    \vspace{0.3mm}

    \noindent
    \begin{minipage}[c]{0.10\textwidth}
        \centering
        \scriptsize\textbf{S-NT Near (frame 700)}
    \end{minipage}
    \begin{subfigure}[c]{0.215\textwidth}
        \includegraphics[width=\linewidth,height=2.8cm]{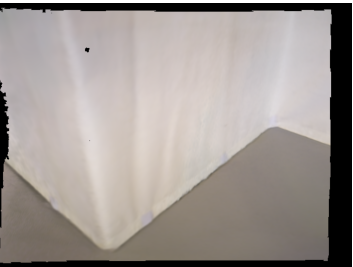}\par
        \centering
        {\scriptsize PSNR: 27.59}
    \end{subfigure}
    \begin{subfigure}[c]{0.215\textwidth}
        \includegraphics[width=\linewidth,height=2.8cm]{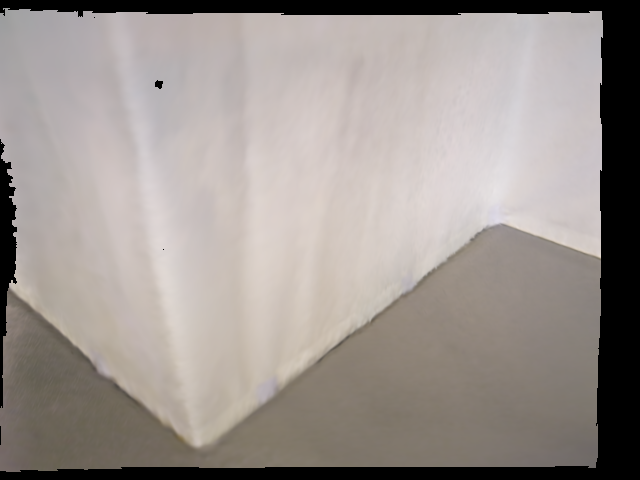}\par
        \centering
        {\scriptsize PSNR: 27.53}
    \end{subfigure}
    \begin{subfigure}[c]{0.215\textwidth}
        \includegraphics[width=\linewidth,height=2.8cm]{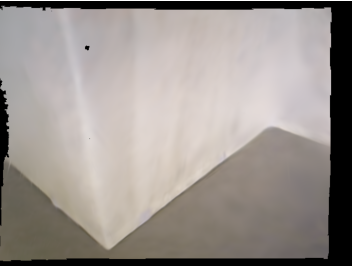}\par
        \centering
        {\scriptsize PSNR: 29.31}
    \end{subfigure}
    \begin{subfigure}[c]{0.215\textwidth}
        \includegraphics[width=\linewidth,height=2.8cm]{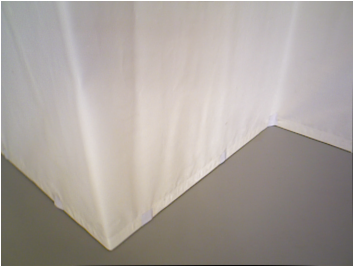}\par
        \centering
        {\scriptsize\phantom{PSNR: 00.00}}
    \end{subfigure}

    \vspace{1mm}

    \noindent
    \begin{minipage}[c]{0.10\textwidth}
        \centering
        \scriptsize\textbf{S-NT Near Val. (frame 200)}
    \end{minipage}
    \begin{subfigure}[c]{0.215\textwidth}
        \includegraphics[width=\linewidth,height=2.8cm]{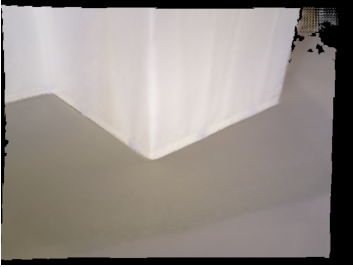}\par
        \centering
        {\scriptsize PSNR: 28.96}
    \end{subfigure}
    \begin{subfigure}[c]{0.215\textwidth}
        \includegraphics[width=\linewidth,height=2.8cm]{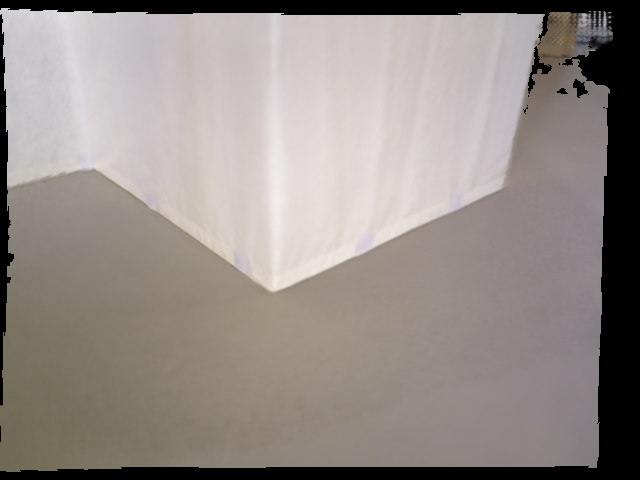}\par
        \centering
        {\scriptsize PSNR: 24.69}
    \end{subfigure}
    \begin{subfigure}[c]{0.215\textwidth}
        \includegraphics[width=\linewidth,height=2.8cm]{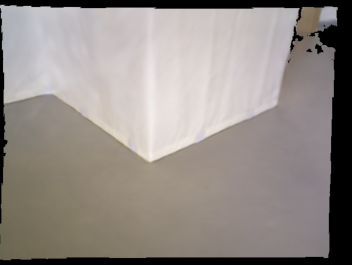}\par
        \centering
        {\scriptsize PSNR: 29.33}
    \end{subfigure}
    \begin{subfigure}[c]{0.215\textwidth}
        \includegraphics[width=\linewidth,height=2.8cm]{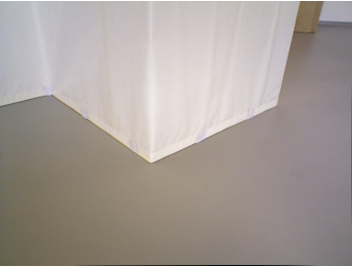}\par
        \centering
        {\scriptsize\phantom{PSNR: 00.00}}
    \end{subfigure}

    \vspace{1mm}

    \noindent
    \begin{minipage}[c]{0.10\textwidth}
        \centering
        \scriptsize\textbf{S-NT Far (frame 200)}
    \end{minipage}
    \begin{subfigure}[c]{0.215\textwidth}
        \includegraphics[width=\linewidth,height=2.8cm]{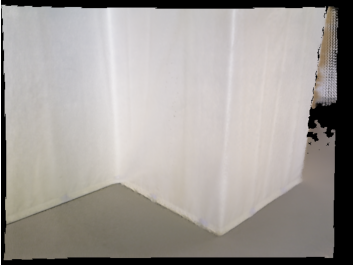}\par
        \centering
        {\scriptsize PSNR: 31.74}
    \end{subfigure}
    \begin{subfigure}[c]{0.215\textwidth}
        \includegraphics[width=\linewidth,height=2.8cm]{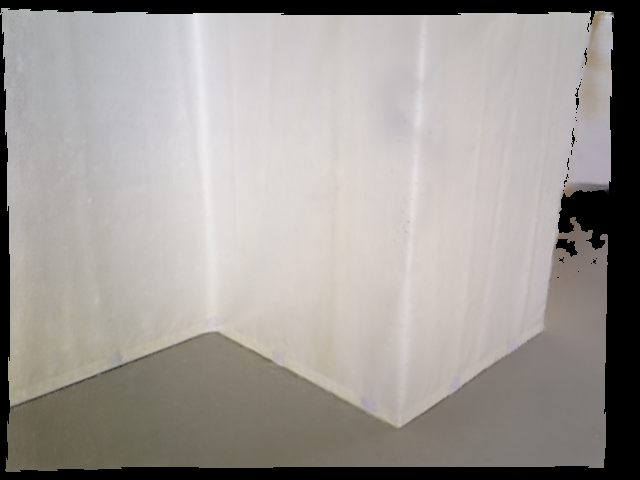}\par
        \centering
        {\scriptsize PSNR: 27.81}
    \end{subfigure}
    \begin{subfigure}[c]{0.215\textwidth}
        \includegraphics[width=\linewidth,height=2.8cm]{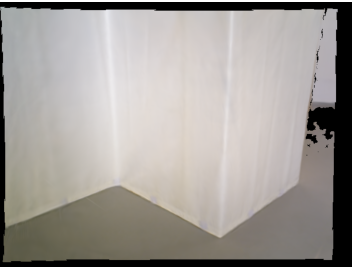}\par
        \centering
        {\scriptsize PSNR: 31.35}
    \end{subfigure}
    \begin{subfigure}[c]{0.215\textwidth}
        \includegraphics[width=\linewidth,height=2.8cm]{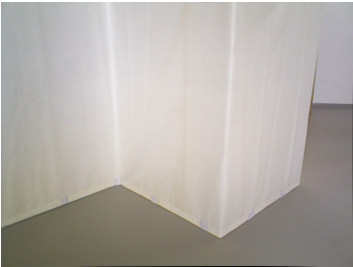}\par
        \centering
        {\scriptsize\phantom{PSNR: 00.00}}
    \end{subfigure}

    \vspace{1mm}

    \noindent
    \begin{minipage}[c]{0.10\textwidth}
        \centering
        \scriptsize\textbf{S-NT Far Val. (frame 400)}
    \end{minipage}
    \begin{subfigure}[c]{0.215\textwidth}
        \includegraphics[width=\linewidth,height=2.8cm]{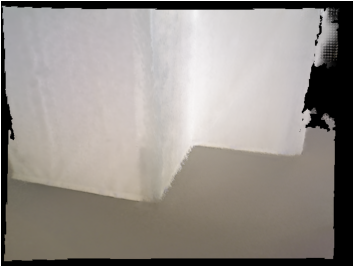}\par
        \centering
        {\scriptsize PSNR: 30.72}
    \end{subfigure}
    \begin{subfigure}[c]{0.215\textwidth}
        \includegraphics[width=\linewidth,height=2.8cm]{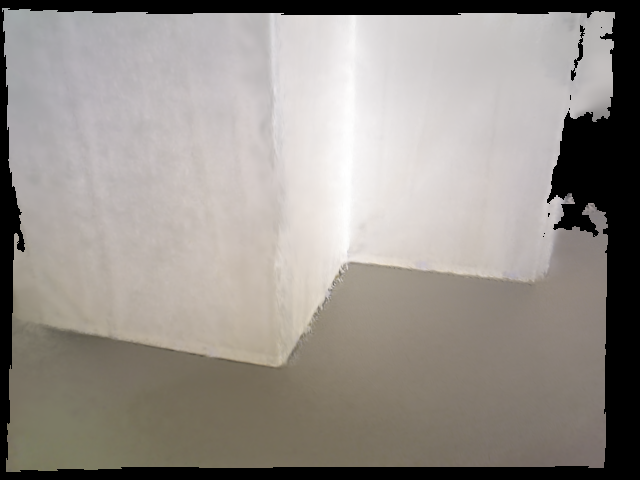}\par
        \centering
        {\scriptsize PSNR: 27.52}
    \end{subfigure}
    \begin{subfigure}[c]{0.215\textwidth}
        \includegraphics[width=\linewidth,height=2.8cm]{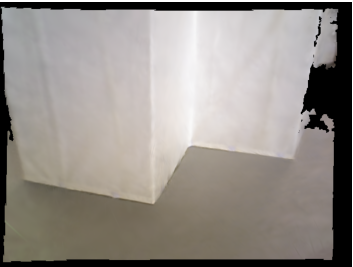}\par
        \centering
        {\scriptsize PSNR: 31.59}
    \end{subfigure}
    \begin{subfigure}[c]{0.215\textwidth}
        \includegraphics[width=\linewidth,height=2.8cm]{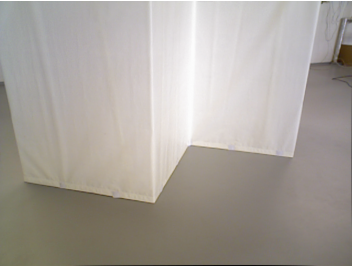}\par
        \centering
        {\scriptsize\phantom{PSNR: 00.00}}
    \end{subfigure}

    \caption{Visual comparison of rendering quality on the TUM RGB-D \textit{structure\_notexture} (S-NT) sequences. PSNR values are averaged over the full sequence.}
    \label{fig:rendering_snt}
\end{figure*}

\begin{figure*}[t]
    \centering

    \noindent
    \begin{minipage}[c]{0.10\textwidth}
        \mbox{}
    \end{minipage}
    \begin{subfigure}[c]{0.215\textwidth}
        \centering
        \makebox[\linewidth][c]{\small GS-ICP-SLAM}
    \end{subfigure}
    \begin{subfigure}[c]{0.215\textwidth}
        \centering
        {\small Spectral GS-SLAM}
    \end{subfigure}
    \begin{subfigure}[c]{0.215\textwidth}
        \centering
        \makebox[\linewidth][c]{\small CR-GS SLAM (Ours)}
    \end{subfigure}
    \begin{subfigure}[c]{0.215\textwidth}
        \centering
        \makebox[\linewidth][c]{\small GT}
    \end{subfigure}

    \vspace{1mm}

    \noindent
    \begin{minipage}[c]{0.10\textwidth}
        \centering
        \scriptsize\textbf{Reflective Area (frame 100)}
    \end{minipage}
    \begin{subfigure}[c]{0.215\textwidth}
        \includegraphics[width=\linewidth,height=2.1cm]{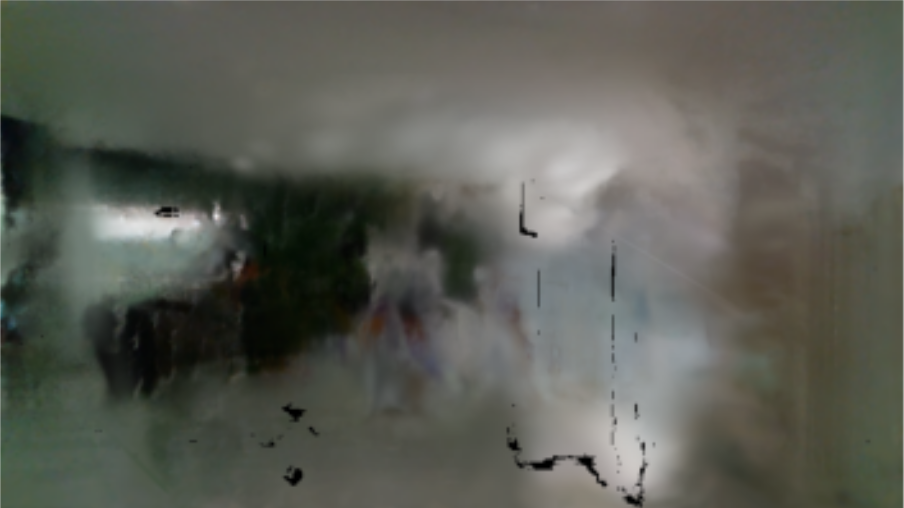}\par
        
    \end{subfigure}
    \begin{subfigure}[c]{0.215\textwidth}
        \includegraphics[width=\linewidth,height=2.1cm]{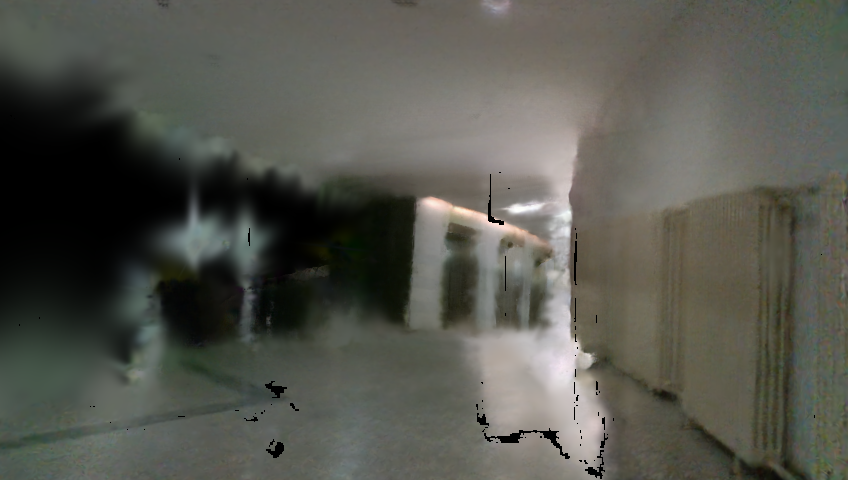}\par
    
    \end{subfigure}
    \begin{subfigure}[c]{0.215\textwidth}
        \includegraphics[width=\linewidth,height=2.1cm]{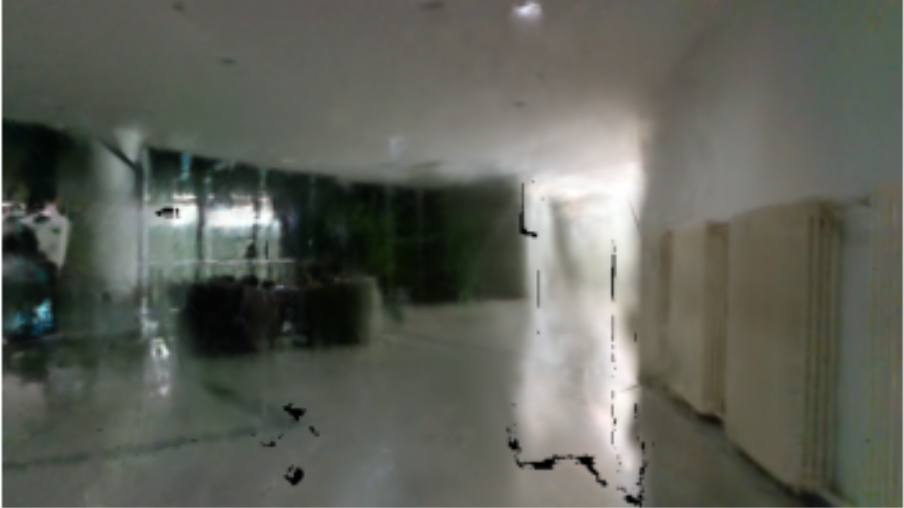}\par

    \end{subfigure}
    \begin{subfigure}[c]{0.215\textwidth}
        \includegraphics[width=\linewidth,height=2.1cm]{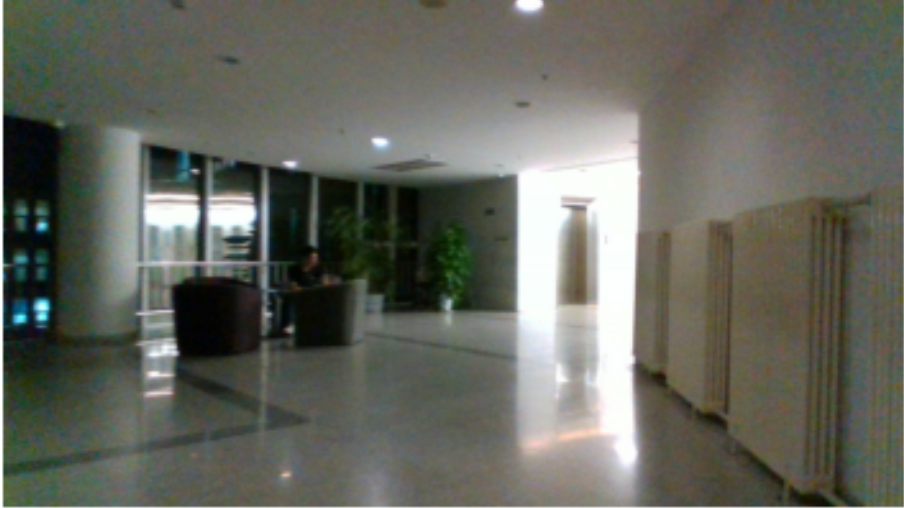}\par
        
    \end{subfigure}

    \vspace{1mm}

    \noindent
    \begin{minipage}[c]{0.10\textwidth}
        \centering
        \scriptsize\textbf{White Wall (frame 600)}
    \end{minipage}
    \begin{subfigure}[c]{0.215\textwidth}
        \includegraphics[width=\linewidth,height=2.1cm]{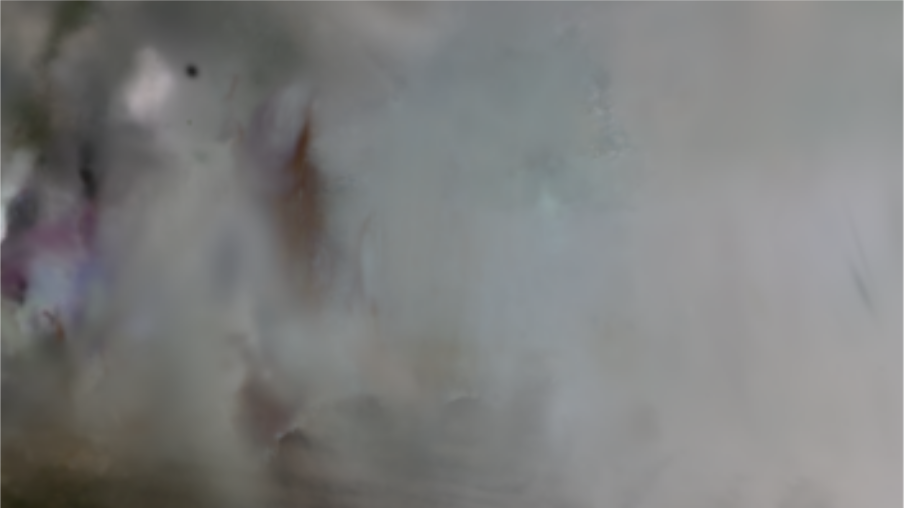}\par
        
    \end{subfigure}
    \begin{subfigure}[c]{0.215\textwidth}
        \includegraphics[width=\linewidth,height=2.1cm]{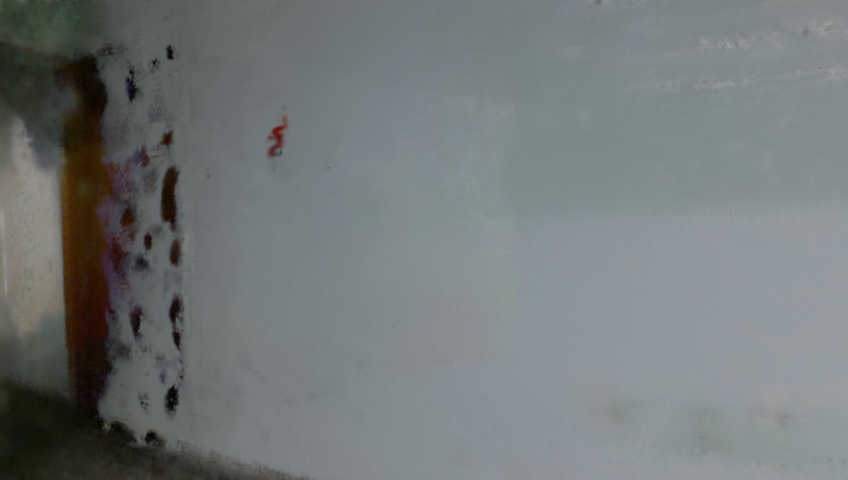}\par
        
    \end{subfigure}
    \begin{subfigure}[c]{0.215\textwidth}
        \includegraphics[width=\linewidth,height=2.1cm]{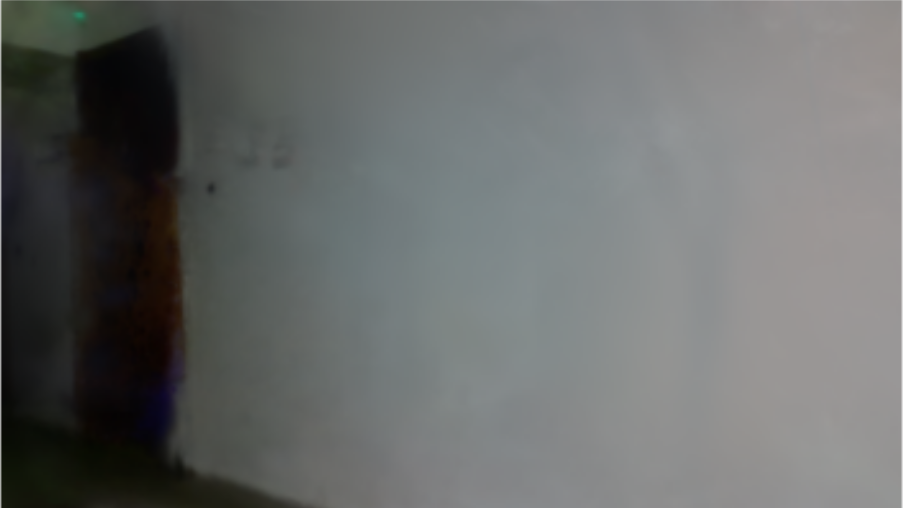}\par
        
    \end{subfigure}
    \begin{subfigure}[c]{0.215\textwidth}
        \includegraphics[width=\linewidth,height=2.1cm]{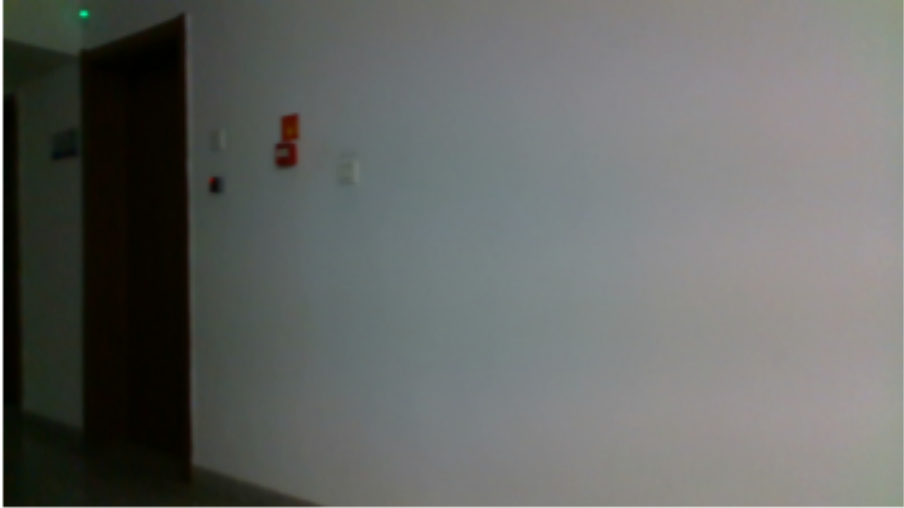}\par

    \end{subfigure}

    \vspace{1mm}

    \noindent
    \begin{minipage}[c]{0.10\textwidth}
        \centering
        \scriptsize\textbf{Long Corridor (frame 1000)}
    \end{minipage}
    \begin{subfigure}[c]{0.215\textwidth}
        \includegraphics[width=\linewidth,height=2.1cm]{figures/gsicp_slam_rendered.png}\par
        
    \end{subfigure}
    \begin{subfigure}[c]{0.215\textwidth}
        \includegraphics[width=\linewidth,height=2.1cm]{figures/spectral_slam_rendered.png}\par
        
    \end{subfigure}
    \begin{subfigure}[c]{0.215\textwidth}
        \includegraphics[width=\linewidth,height=2.1cm]{figures/our_rendered.png}\par
        
    \end{subfigure}
    \begin{subfigure}[c]{0.215\textwidth}
        \includegraphics[width=\linewidth,height=2.1cm]{figures/ground_truth.png}\par
        
    \end{subfigure}

    \vspace{1mm}

    \noindent
    \begin{minipage}[c]{0.10\textwidth}
        \centering
        \scriptsize\textbf{Room (frame 1600)}
    \end{minipage}
    \begin{subfigure}[c]{0.215\textwidth}
        \includegraphics[width=\linewidth,height=2.1cm]{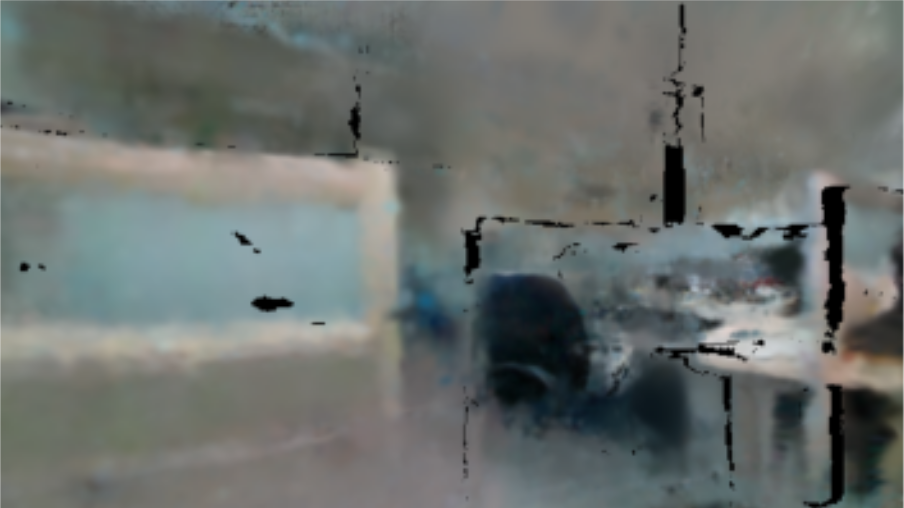}\par
        \centering
        {\scriptsize PSNR: 17.15}
    \end{subfigure}
    \begin{subfigure}[c]{0.215\textwidth}
        \includegraphics[width=\linewidth,height=2.1cm]{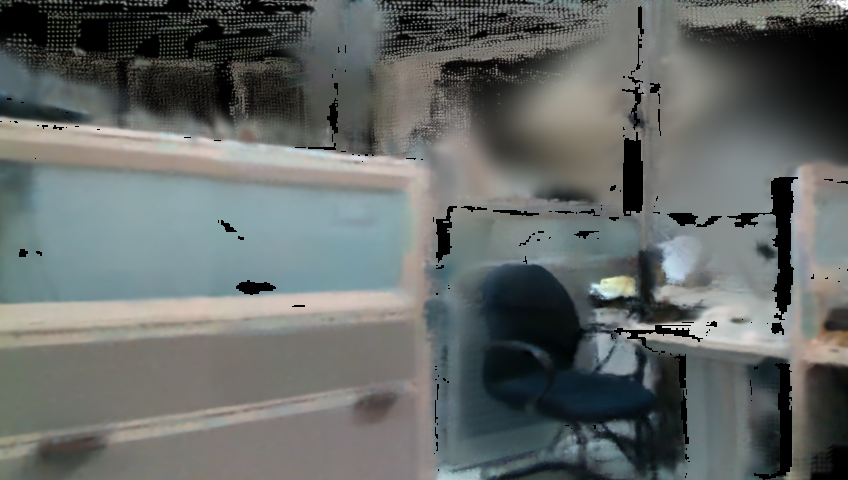}\par
        \centering
        {\scriptsize PSNR: 18.38}
    \end{subfigure}
    \begin{subfigure}[c]{0.215\textwidth}
        \includegraphics[width=\linewidth,height=2.1cm]{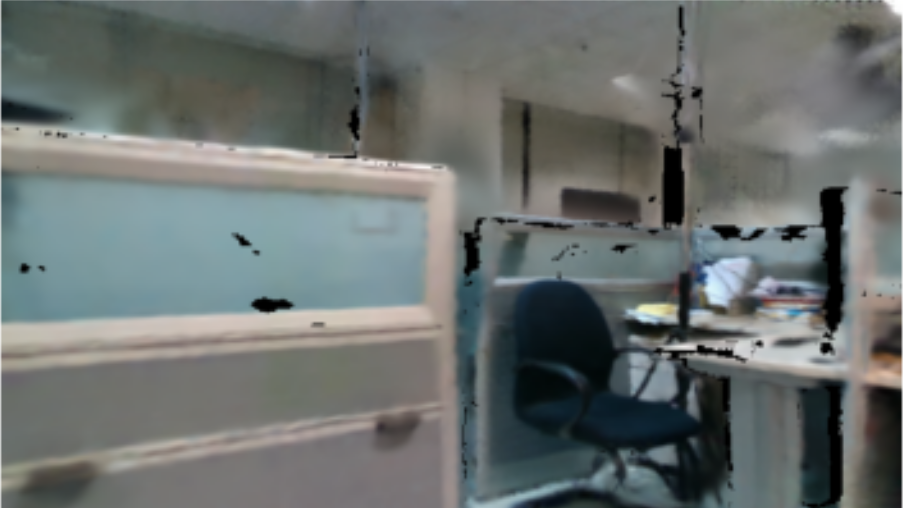}\par
        \centering
        {\scriptsize PSNR: 22.51}
    \end{subfigure}
    \begin{subfigure}[c]{0.215\textwidth}
        \includegraphics[width=\linewidth,height=2.1cm]{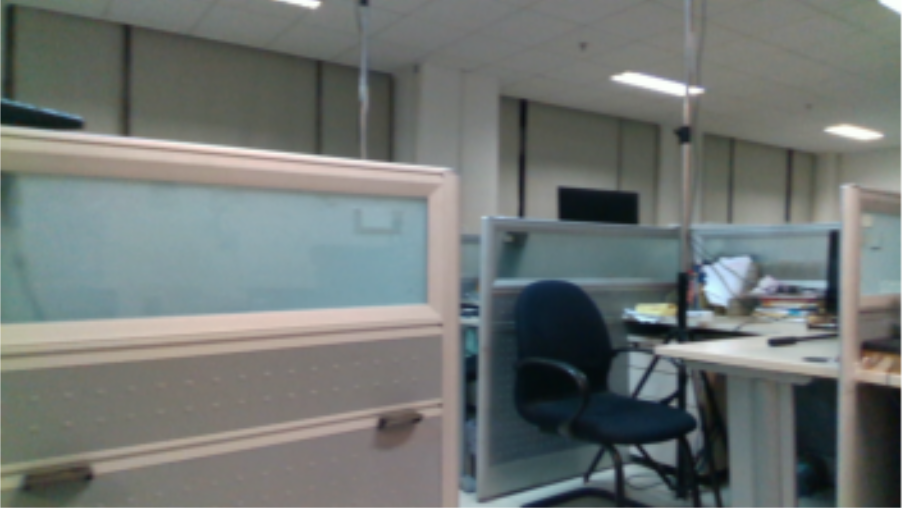}\par
        \centering
        {\scriptsize\phantom{PSNR: 00.00}}
    \end{subfigure}

    \caption{Visual comparison of rendering quality across the OpenLORIS \textit{Corridor1-4} sequence. Four different parts of the sequence are shown. The PSNR values are averaged over the full sequence.}
    \label{fig:rendering_comparison_loris}
\end{figure*}

Figures \ref{fig:rendering_tum}, \ref{fig:rendering_nst}, \ref{fig:rendering_snt}, \ref{fig:rendering_comparison_loris} show rendered views from the TUM and OpenLORIS sequences, compared with GS-ICP SLAM \cite{10.1007/978-3-031-72764-1_11}, Spectral GS-SLAM \cite{tan2026spectral} and ground-truth images (GT). The PSNR reported under each image is averaged over the full sequence (Table \ref{tab:rendering}). Since the proposed method uses the mapper of GS-ICP SLAM, the differences between the two rendered images reflect the quality of the estimated poses: the more consistent the poses, the better the Gaussians from different frames align in the map. 

On the non-degenerate sequences (Fig. \ref{fig:rendering_tum}) and on the textureless sequences (Fig. \ref{fig:rendering_snt}), all methods track reliably and the renderings are visually similar. Our method still achieves the highest PSNR on six out of seven sequences. On the remaining one, S-NT Far, GS-ICP SLAM presents the highest PSNR value ($31.74$ dB), with our method close behind ($31.35$ dB).

On the structureless sequences (Fig.~\ref{fig:rendering_nst}), G-ICP is unconstrained and slides along the flat plane. The resulting pose drift corrupts the GS-ICP SLAM map. Both our method and Spectral GS-SLAM produce more consistent pose estimates by combining the geometric source with visual information. Our method achieves the highest PSNR values on all four sequences, $5.8$-$7.8$ dB above GS-ICP SLAM and $2.0$-$4.2$ dB above Spectral GS-SLAM.

Furthermore, Fig.~\ref{fig:rendering_comparison_loris} shows four parts of the OpenLORIS \textit{Corridor1-4} sequence: a reflective area, a white wall, the straight corridor and the final room. These regions combine weak geometry, missing texture and reflections. Although some drift remains in this $70$ m long sequence, our method preserves a more coherent reconstruction, compared to the other two methods. Our system raises the PSNR from $17.15$ dB (GS-ICP SLAM) and $18.38$ dB (Spectral GS-SLAM) to $22.51$ dB.

\section{Information Consistency Evaluation}

This section details the definition of the ANEES and the protocol used to obtain the results in Sec.~\ref{sec:info_consistency_analysis}. All quantities are logged by the tracker during the runs and are not re-evaluated offline.

\paragraph{ANEES definition}
Let $\hat{\mathbf{T}}_{k}$ be an estimate of the pose of frame $k$, $\mathbf{T}^{\mathrm{ref}}_k$ its reference value. The normalized estimation error squared (NEES) is computed as:
\begin{equation}
  \mathrm{NEES}_k \;=\; \boldsymbol{\epsilon}_k^\top\,\mathbf{M}_k\,\boldsymbol{\epsilon}_k ,
\end{equation}

\noindent with $\mathbf{M}_k$ being the information claimed by the estimator and $\boldsymbol{\epsilon}_k\in\mathbb{R}^6$ the estimation error in the tangent space.

The average NEES, over a set of $K$ frames, is
\begin{equation}
  \mathrm{ANEES} \;=\; \frac{1}{6K}\sum_{k=1}^{K}\mathrm{NEES}_k .
\end{equation}

If the claimed covariance $\mathbf M_k^{-1}$ matches the actual error, then $\mathrm{NEES}_k\sim\chi^2_6$ and $\mathrm{ANEES}\approx 1$. Therefore, $\mathrm{ANEES}>1$ indicates over-confidence, while $\mathrm{ANEES}<1$ indicates a conservative covariance.

\paragraph{Evaluation Protocol}
For each source term $m$, both the conventional information $\mathbf{M}_k=\mathbf{H}_m$ and the refined information $\mathbf{M}_k=\tilde{\mathbf{H}}_m$ are tested against the error of the term's own estimate. The matrices considered $\tilde{\mathbf{H}}_g$ and $\tilde{\mathbf{H}}_c$ are those used in the last finest-level Gauss-Newton iterate, therefore, they include the tile correction, the cross-source correction and the Geman-McClure weights.

Additionally, since the correction preserves the minimizer, $\tilde{\mathbf{H}}_m^+\tilde{\mathbf{g}}_m=\mathbf{H}_m^+\mathbf{g}_m$, $\mathbf{H}_m$ and $\tilde{\mathbf{H}}_m$ are evaluated on the same error in every frame, and only the claimed covariance differs.

The error is computed as:
\begin{equation}
  \boldsymbol{\epsilon}_k \;=\; \mathrm{Log}\big((\mathbf{T}^{\mathrm{lin}}_k)^{-1}\hat{\mathbf{T}}_{k}\big) - \mathrm{Log}\big((\mathbf{T}^{\mathrm{lin}}_k)^{-1}\mathbf{T}^{\mathrm{ref}}_k\big).
\end{equation}

\noindent where $\mathbf{T}^{\mathrm{lin}}_k$ is the pose at which the finest Gauss–Newton step was computed.

The reference is computed from the ground-truth relative motion and the tracker's previous pose $\mathbf{T}_{k-1}$:
\begin{equation}
  \mathbf{T}^{\mathrm{ref}}_k \;=\; \mathbf{T}_{k-1}\,\big(\mathbf{T}^{\mathrm{gt}}_{k-1}\big)^{-1}\,\mathbf{T}^{\mathrm{gt}}_k .
\end{equation}

\section{Sensitivity analysis} \label{sec:sensitivity}
\begin{table*}[t]
\centering
\caption{Sensitivity analysis, median RMSE (m). The default value of each parameter is reported beside the parameter name.}
\label{tab:rmse_sensitivity_analysis}
\scriptsize
\setlength{\tabcolsep}{3pt}
\renewcommand{\arraystretch}{0.8}
\resizebox{0.8\textwidth}{!}{%
\begin{tabular}{lcccccc}
\toprule
\textbf{Selected value}
& \textbf{FR2 XYZ}
& \textbf{NS-T Near}
& \textbf{NS-T Far}
& \textbf{S-NT Near}
& \textbf{S-NT Far}
& \textbf{Corridor1-4} \\

\midrule
\multicolumn{7}{c}{\textit{Default Method}} \\
\midrule
Default & 0.0201 & 0.0480 & 0.0698 & 0.0616 & 0.0414 & 3.6262 \\
\midrule
\multicolumn{7}{c}{\textit{Velocity Window $N_v$ - 10}} \\
\midrule
5  & 0.0205 & 0.0528 & 0.0683 & 0.0615 & 0.0421 & 4.3285 \\
7  & 0.0206 & 0.0601 & 0.0808 & 0.0713 & 0.0398 & 4.3218 \\
14 & 0.0193 & 0.0516 & 0.0787 & 0.0601 & 0.0433 & 4.1414 \\
20 & 0.0192 & 0.0647 & 0.0977 & 0.0548 & 0.0426 & 4.2181 \\
\midrule
\multicolumn{7}{c}{\textit{Coarse Correspondence Distance $d_{\mathrm{max}}$ - 0.10}} \\
\midrule
0.05 & 0.0194 & 0.0543 & 0.0883 & 0.0775 & 0.0410 & 4.1019 \\
0.07 & 0.0193 & 0.0441 & 0.0789 & 0.0891 & 0.0407 & 4.0669 \\
0.14 & 0.0201 & 0.0655 & 0.0841 & 0.0927 & 0.0399 & 4.3792 \\
0.2  & 0.0192 & 1.2841 & 0.1533 & 0.0522 & 0.0417 & 4.1360 \\
\midrule
\multicolumn{7}{c}{\textit{Geometric CSC $\chi^2_{\mathrm{CSC_g}}$} - 16.81} \\
\midrule
12.59 & 0.0200 & 0.0505 & 0.0739 & 0.0733 & 0.0413 & 3.5151 \\
14.45 & 0.0201 & 0.0783 & 0.1481 & 0.0629 & 0.0415 & 4.2953 \\
18.55 & 0.0199 & 0.0563 & 0.0773 & 0.0745 & 0.0419 & 3.9795 \\
22.46 & 0.0202 & 0.0442 & 0.1147 & 0.0419 & 0.0399 & 4.2611 \\
\midrule
\multicolumn{7}{c}{\textit{Photometric CSC Threshold $\chi^2_{\mathrm{CSC_c}}$ - 12.59}} \\
\midrule
8.56  & 0.0200 & 0.0587 & 0.0784 & 0.0915 & 0.0415 & 4.4839 \\
10.64 & 0.0202 & 0.0549 & 0.0911 & 0.0534 & 0.0399 & 4.1597 \\
14.45 & 0.0202 & 0.0489 & 0.0735 & 0.0645 & 0.0404 & 4.1145 \\
16.81 & 0.0199 & 0.0506 & 0.1115 & 0.0734 & 0.0401 & 3.4038 \\
\midrule
\multicolumn{7}{c}{\textit{Photometric CR Tile Size - 16}} \\
\midrule
8  & 0.0203 & 0.0471 & 0.1137 & 0.1418 & 0.0411 & 4.2254 \\
12 & 0.0203 & 0.0631 & 0.0854 & 0.1095 & 0.0445 & 4.3446 \\
24 & 0.0206 & 0.0520 & 0.0632 & 0.1731 & 0.0489 & 3.9944 \\
32 & 0.0196 & 0.0527 & 0.1185 & 0.1048 & 0.0408 & 4.1242 \\
\midrule
\multicolumn{7}{c}{\textit{Geometric CR Tile Size - 8}} \\
\midrule
4  & 0.0196 & 0.0502 & 0.1261 & 0.0916 & 0.0417 & 4.0758 \\
6  & 0.0201 & 0.0549 & 0.0751 & 0.0552 & 0.0421 & 4.3082 \\
12 & 0.0197 & 0.0481 & 0.0995 & 0.1026 & 0.0414 & 3.9431 \\
16 & 0.0199 & 0.0492 & 0.0908 & 0.1015 & 0.0410 & 4.2160 \\
\midrule
\multicolumn{7}{c}{\textit{Geometric Geman-McClure Parameter $k_{\mathrm{g}}$ - 7.28}} \\
\midrule
3.64 & 0.0204 & 0.0371 & 0.1246 & 0.1053 & 0.0426 & 3.5644 \\
5.15 & 0.0202 & 0.0576 & 0.0635 & 0.0807 & 0.0406 & 3.6517 \\
10.3 & 0.0199 & 0.0503 & 0.0932 & 0.0522 & 0.0416 & 3.9851 \\
14.6 & 0.0198 & 0.0511 & 0.1144 & 0.0544 & 0.0406 & 4.1234 \\
\midrule
\multicolumn{7}{c}{\textit{Photometric Geman-McClure Parameter $k_{\mathrm{c}}$ - 3.79}} \\
\midrule
1.9 & 0.0226 & 0.0539 & 0.3327 & 0.1508 & 0.0461 & 4.6390 \\
2.7 & 0.0206 & 0.0587 & 0.1006 & 0.0977 & 0.0355 & 4.3070 \\
5.4 & 0.0194 & 0.0846 & 0.0556 & 0.0951 & 0.0382 & 3.9490 \\
7.6 & 0.0211 & 0.0463 & 0.0861 & 0.0527 & 0.0399 & 3.7627 \\
\bottomrule
\end{tabular}%
}
\end{table*}

A sensitivity analysis was conducted to test the robustness of CR-GS SLAM to its key parameters. The analysis was conducted varying each parameter individually around its default value ($N_v{=}10$, $d_{\max}{=}0.10$\,m, $\chi^2_{\mathrm{CSC_g}}{=}16.81$, $\chi^2_{\mathrm{CSC_c}}{=}12.59$,
photometric CR tile $16$\,px, geometric CR tile $8$\,px, $k_g{=}7.28$, $k_c{=}3.79$), testing $0.5\times$, $0.7\times$, $1.4\times$ $2\times$ each default value. The $CSC$ thresholds are taken from the $\chi^2_6$ quantiles between $80\%$ and $99.9\%$. Table \ref{tab:rmse_sensitivity_analysis} reports the median RMSE over five runs of the analysis conducted on six representative sequences.  

On the FR2 XYZ sequence, where both geometry and texture are informative, the method is insensitive to parameter changes, within the selected values. Across the 32 configurations the RMSE stays within $1.9 - 2.3$ cm. On Corridor1-4 the error stays between $3.40 - 4.64$ m always well below GS-ICP SLAM ($11.81$ m) and below Spectral GS-SLAM ($4.56$ m) in almost all configurations.

Sensitivity concentrates where a single source carries the pose: the structureless sequences (NS-T), where tracking relies on texture and the textureless sequences (S-NT) where it relies on geometry. Two settings stand out.

First, a wide coarse correspondence distance,  $d_{max} = 0.2$ m, lets G-ICP associate distant points on the flat plane and slide along it. In structureless scenes, the geometric constraints are already weak, and these wrong associations further weaken them. As a result, the error grows to $1.28$\,m on NS-T Near and to $15.3$\,cm on NS-T Far. Smaller variations in $d_{max}$ have no significant effect.

Second, a tight photometric Geman-McClure scale, $k_c=1.9$, rejects a large portion of the photometric residuals. This removes  most of the texture information on which the structureless scenes depend. Therefore, the tracking on NS-T Far sequence degrades and its RMSE reaches 33.3 cm, against 6.98 cm on its default value.

The photometric tile size also produces noticeable variations. S-NT Near is the only sequence on which every alternative value increases the error. In this case, smaller tiles no longer contain the correlated residuals of a texture poor surface, so the over-confident photometric term is under corrected, while larger tiles leave too few clusters for reliable estimations.

The remaining variations are smaller and mostly non-monotonic, which points to run-to-run variation rather than a systematic trend. Overall, the default configuration offers the best trade-off across sequences. Although some parameter variations improve accuracy on individual sequences, none consistently outperforms the default configuration across all six evaluated sequences. The default configuration keeps all TUM sequences below 10 cm error, and no single parameter needs per sequence tuning.

\section{Limitations and Future work}
The cluster-robust (CR) correction removes a large part of the overconfidence in each term, but not all of it. On the OpenLORIS corridor sequences, for example, the correction reduces the information assigned to each term, but it remains overconfident. Future work could investigate whether scene-adaptive clusters, defined using planar segments or depth distributions instead of fixed image tiles, could provide better-calibrated information. 

Second, the proposed correction only models correlation within each term, errors shared between the geometric and photometric terms, such as map errors, are not modeled. Additionally, frame-wide errors that escape tile-based analysis may be detected through cross-source consistency checks when the registration estimates disagree with the motion prior. A more informative motion source, such as IMU or legged or wheel odometry, would make this check more reliable.

Finally, the system has no loop closure, so drift might build up on long sequences. The addition of loop closure might be a possible direction for future work.

\section{Code}

The code will be made available upon acceptance at \href{https://github.com/iit-DLSLab/CR-GS-SLAM}{https://github.com/iit-DLSLab/CR-GS-SLAM}.

\end{document}